\documentclass{article}

 \usepackage[main, final]{neurips_2026}

\usepackage[utf8]{inputenc} 
\usepackage[T1]{fontenc}    
\usepackage{hyperref}       
\usepackage{url}            
\usepackage{booktabs}       
\usepackage{amsfonts}       
\usepackage{nicefrac}       
\usepackage{microtype}      
\usepackage{xcolor}         
\usepackage{bbm}   
\usepackage{graphicx}
\usepackage{amsmath}
\usepackage{amssymb}
\usepackage{amsthm}
\usepackage[capitalize,noabbrev]{cleveref}
\usepackage{nicematrix}
\usepackage{makecell}
\usepackage{algorithm}
\usepackage{algorithmic}
\usepackage{wrapfig}
\usepackage{tcolorbox}

\theoremstyle{plain}
\newtheorem{theorem}{Theorem}[section]
\newtheorem{proposition}[theorem]{Proposition}
\newtheorem{lemma}[theorem]{Lemma}
\newtheorem{corollary}[theorem]{Corollary}
\theoremstyle{definition}

\newtheorem{assumption}[theorem]{Assumption}
\theoremstyle{remark}

\newcommand{\vct}{\boldsymbol}

\title{Hessian-Dependent Sample Complexity in Zeroth-Order Stochastic Optimization: Suboptimality of Convex-Support Sampling and Optimal Sample Complexity}

\author{
  Mengtian Hong \\
  University of Glasgow \\
  \texttt{2960081H@student.gla.ac.uk}
  \And
  Jason D. Lee \\
  University of California, Berkeley \\
  \texttt{jasondlee@berkeley.edu}
  \And
  Qian Yu \\
  University of California, Santa Barbara \\
  \texttt{qianyu02@ucsb.edu}
}

\begin{document}

\maketitle

\begin{abstract}
Zeroth-order stochastic optimization is a fundamental formulation that arises in real-world design problems where gradients are inaccessible.
A central challenge in this pursuit is to design gradient estimators and optimization algorithms under noisy, function-only feedback that exploit local Hessian geometry to achieve optimal sample efficiency.
We introduce the Spectrally Grouped Estimator (SGE), a novel gradient estimator  that samples over a non-convex union of sphere sections, and utilize it to build an algorithm that achieves order-wise improved Hessian-dependent simple regrets over second-order smooth, strongly convex functions compared to 
conventional convex-sets sampling  baseline methods. 
We complement these results with the first tight analyses of the baseline schemes, revealing a shared performance bottleneck and thus emphasizing the necessity of non-convex sampling for optimality.
We further establish matching converse bounds that tightly characterize the optimal sample complexities within general subclasses of functions sharing the same Hessian at the global minimum, thereby proving the universal optimality of SGE with respect to the 
Hessian-dependent rates. 
This fully resolves an open conjecture from the preliminary version of this work.
\end{abstract}

\section{Introduction}

Stochastic zeroth-order optimization investigates the learning process when the only available resource is a noisy function value oracle. 
The goal is to develop an algorithm that interacts with an oracle, sequentially acquiring noisy function evaluations to identify a point that minimizes the simple regret. 
Research under this topic  has largely been directed towards clarifying the behavior of  minimax sample complexities under a variety of regularity conditions. 
Foundational studies have investigated the optimal rates for both general and strongly convex functions \citep{shamir2017, duchi2015}, as well as  
the comprehension of optimal rates for functions characterized by Lipschitz continuity ~\citep{agarwal2013, lattimore2021, bubeck2021} or Lipschitz gradients ~\citep{besbes2015, agarwal2010, shamir2013, hazan2014}. 
While optimal rates are well-studied for such function classes,  recent attention has shifted to higher-order smoothness ~\citep{agarwal2013, lattimore2021, bubeck2021, besbes2015, agarwal2010, hazan2014}. 
However, most of these studies target minimax rates that characterize worst-case performance over an entire function class, leaving open the question of how instance-specific geometry, namely the spectral structure of the Hessian at the global minimizer, determines the optimal sample complexity for a given problem instance.

This work 
focuses on the scenario within the second-order smoothness conditions,  
building on the minimax framework of \citet{yu2024arxiv} while targeting a strictly finer characterization.
In particular, the minimax rate reflects the hardest instance within the function class and does not distinguish between instances whose Hessian spectra differ substantially, whereas the difficulty of a specific instance is in fact governed by the full eigenvalue distribution of its Hessian.
While \citet{yu2024arxiv} establish the minimax rate 
$O(dT^{-2/3})$ over the full smooth strongly convex class, 
this worst-case rate does not capture how the Hessian 
spectrum at the global optimizer affects sample complexity. 
To address this challenge, we formulate and study the minimax regret 
over subclasses 
of functions whose Hessian at 
the global minimizer equals a fixed matrix $H$, targeting optimal 
instance-dependent rates that reflect the full spectral 
geometry of $H$.

\begin{wrapfigure}{r}{0.74\columnwidth}
  \vspace{-8pt}
  \centering
  \includegraphics[width=0.72\columnwidth]{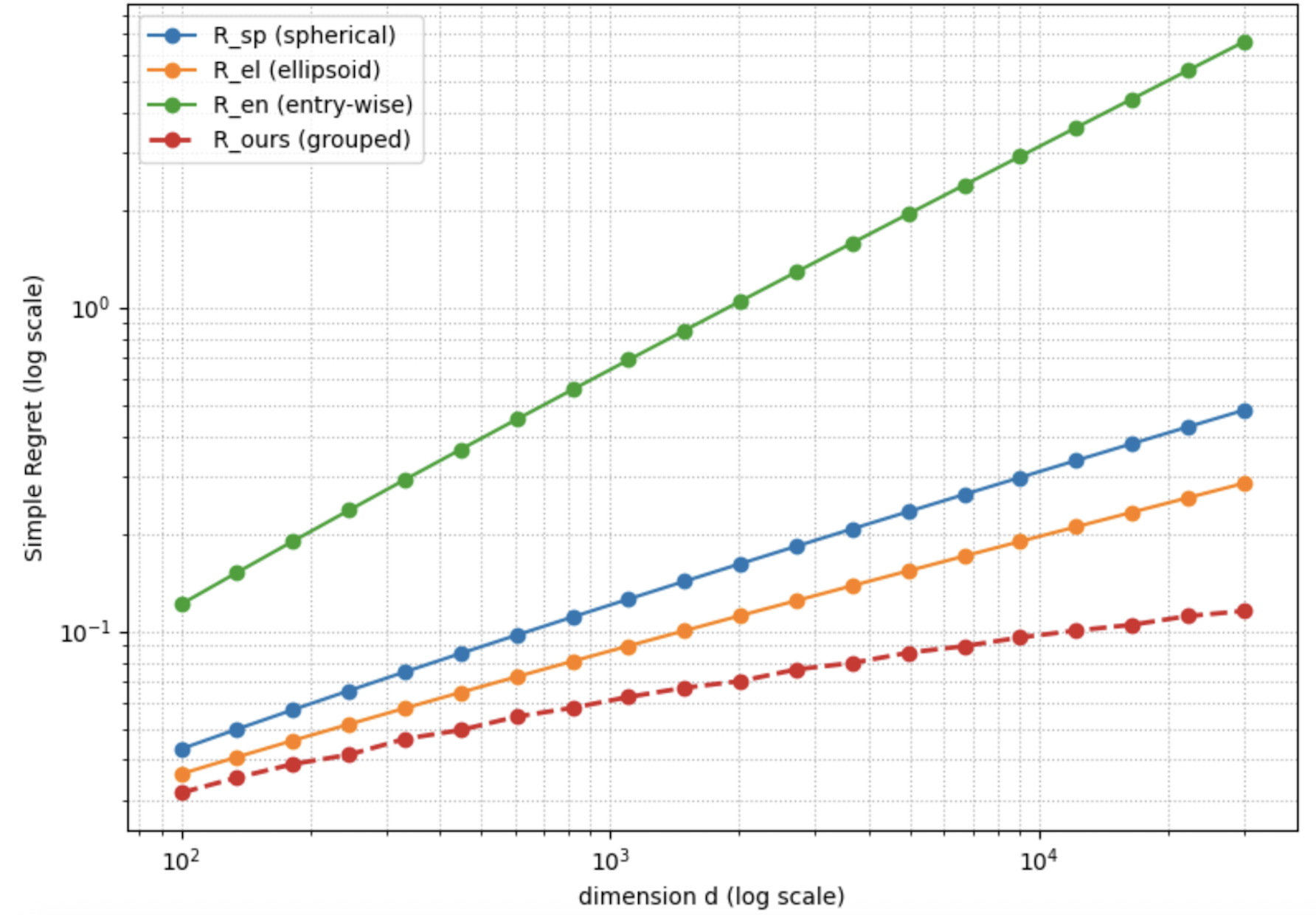}
  \caption{An illustration of the order-wise gain of the proposed scheme over baseline designs for a representative instance where the Hessian eigenvalues at the global minimizer are equally spaced ($H_i = iM$ for $i=1,\dots,d$). The simple regrets are normalized by a common factor $\rho^{2/3} T^{-2/3} M^{-1}$.}
  \label{fig:poly_comp}
  \vspace{-8pt}
\end{wrapfigure}

The principal challenge in obtaining these instance-dependent rates is designing a gradient estimator that fully exploiting the Hessian geometry.
The conventional approach is to sample within a single convex body (or on its boundary), a strategy that encompasses both isotropic sampling on a hypersphere~\citep{agarwal2010, shamir2017, akhavan2020, novitskii2021} and more adaptive, non-isotropic sampling on a hyperellipsoid~\citep{yu2024arxiv, abernethy2009}.
\begin{figure}[t]
  \centering
  \includegraphics[width=\columnwidth]{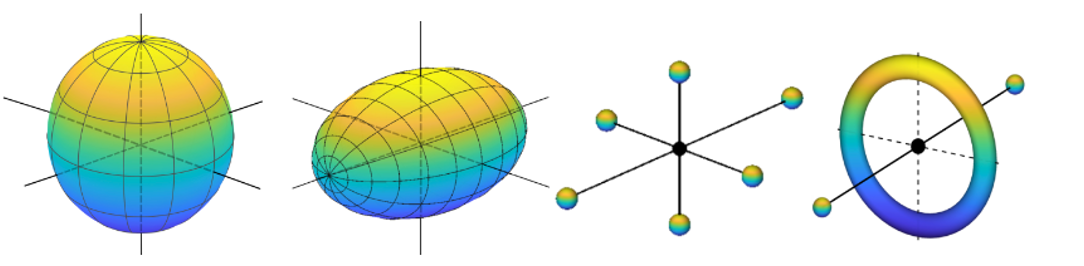}
  \caption{Four gradient estimation geometries: spherical sampling (isotropic sampling on a hypersphere), ellipsoidal sampling (anisotropic sampling on a hyperellipsoid), entry-wise sampling (sampling along coordinate axes), and the proposed spectrally grouped estimator (sampling on a union of sphere sections).}
  \label{fig:geometries}
\end{figure}
\begin{table}[tb]
  \centering
  \caption{Comparison of achieved Hessian-dependent simple regrets between the proposed scheme and baseline designs, where $T$ is the total number of function evaluations, $\rho$ is the smoothness parameter, $d$ is the  dimension, $H_{\min}$ is the smallest eigenvalue of the Hessian at the global minimizer, $H_i$ are the corresponding Hessian eigenvalues, and $d_i$ counts eigenvalues within a factor of $2$ of each $H_i$. Our proposed method achieves strictly better simple regrets than all baseline 
  schemes.}
  \label{tab:comparison}
  \resizebox{\textwidth}{!}{%
  \begin{NiceTabular}{cccc}
    \toprule
    \RowStyle{\bfseries}
    Spherical & Ellipsoidal & Entry-wise & 
    \Block[fill=[gray]{0.9}]{1-1}{Ours (Proposed)} \\
    \midrule
    \makecell{$O\!\left( \frac{\rho^{\frac{2}{3}}d^{\frac{1}{3}}}{T^{\frac{2}{3}}H_{\min}^{\frac{1}{3}}}\left(\sum_{i}{H_i}^{-1}\right)^{\frac{2}{3}}\right)$} &
    \makecell{$O\!\left(\frac{\rho^{\frac{2}{3}}}{T^{\frac{2}{3}} H_{\min}^{\frac{1}{3}}}\left(\sum_{i}{H_i^{-\frac{2}{3}}}\right)\right)$} &
    \makecell{$O\!\left(\frac{\rho^{\frac{2}{3}}}{T^{\frac{2}{3}}}\left(\sum_{i}{H_i^{-\frac{3}{5}}}\right)^{\frac{5}{3}}\right)$} &
    \Block[fill=[gray]{0.9}]{1-1}{\makecell{$\mathbf{O\!\left(\frac{\rho^{\frac{2}{3}}}{T^{\frac{2}{3}}}\left(\sum_{i=1}^d{d_i^{-\frac{2}{5}} H_i^{-\frac{3}{5}}}\right)^{\frac{5}{3}}\right)}$}} \\
    \bottomrule
\end{NiceTabular}}
\end{table}
However, our analysis reveals a shared limitation of the spherical and generalized single-ellipsoid estimators studied here:
both have simple regrets that are invariably limited by the smallest eigenvalue of the Hessian, \(H_{\min}\), reflecting a small-eigenvalue bottleneck in which even a single low-curvature direction constrains overall performance.
More broadly, our lower-bound construction implies that any estimator based on uniform sampling from a single convex body remains orderwise suboptimal relative to SGE, even when the sampling body is chosen with complete knowledge of the local Hessian geometry. 
A fully general characterization of convex-body-based sampling strategies, including schemes that alternate or randomize among multiple convex bodies, is beyond the scope of this comparison; such schemes may induce an aggregate non-convex support similar in spirit to SGE.
An alternative, the entry-wise estimator, decomposes the problem along the standard basis, but its prohibitive sample complexity 
renders it highly suboptimal~\citep{blum1954, dai2015}. 
These limitations suggest rethinking the sampling geometry and going beyond a single convex support.
\paragraph{Summary of technical contributions.}
\textbf{(i)} We introduce the Spectrally Grouped Estimator, which partitions the Hessian spectrum into dyadic groups and samples over a nonconvex support formed as a union of spherical sections. Our main theorem establishes that SGE achieves a strictly lower instance-dependent simple regret than the baseline estimators analyzed in this work.
A detailed comparison of the regret bounds is provided in Table~\ref{tab:comparison}.
These gains are particularly pronounced for heterogeneous spectra spanning multiple spectral groups with substantial multiplicities, where SGE separates estimation across groups while retaining joint spherical estimation within each group. 
In particular, for polynomial spectra, the estimator demonstrates orderwise improved dependence on the dimension~$d$, as illustrated in Figure~\ref{fig:poly_comp}.
\textbf{(ii)} We establish 
the tight worst-case regret bounds for three classes of baseline estimators, characterizing the \( H_{\min} \) bottleneck of spherical and generalized single-ellipsoid sampling and the sample inefficiency of entry-wise estimation.
We further establish a corresponding lower bound for the optimal Hessian-dependent instance-dependent rates, 
demonstrating that our proposed achievability guarantees are tight and confirming the universal optimality of our estimator (in the instance-dependent sense of $\mathcal{R}(T; H)$, as defined in \cref{sec2} 
rather than minimax optimality in $d$ and $T$).
\textbf{(iii)} In contrast to previous methodologies that employ convex sampling support, to the best of knowledge, our estimator is the first to intentionally utilize a non-convex geometry. Importantly, our established matching converse bounds  completely characterize the optimal Hessian-dependent sample complexities. 
We summarize our main results in the following theorem.
\begin{tcolorbox}[
  colback=gray!8!white,
  colframe=black!70,
  title={\textbf{Informal Theorem} (Main Result)},
  fonttitle=\bfseries
]
For second-order smooth, strongly convex functions with Hessian $H$ at the minimizer, the optimal simple regret satisfies, asymptotically up to universal constants,
\[
\mathcal{R}(T;\, H) = \Theta\!\left(
  \rho^{2/3} T^{-2/3}
  \left[\sum_k \left(\frac{d_k}{\lambda_k}\right)^{3/5}
  \right]^{5/3}
\right),
\]
where $\lambda_k$ and $d_k$ denote the representative eigenvalue and the number of eigenvalues of the $k$-th dyadic spectral group of $H$. 
This rate is universally achieved by the proposed Spectrally Grouped Estimator (SGE), without prior knowledge of $H$.
\end{tcolorbox}
\paragraph{Related works.}
\textbf{(i) Minimax rates.}
Classical results establish minimax sample complexities for zeroth-order and bandit convex optimization under various regularity conditions \citep{shamir2017, duchi2015, besbes2015, agarwal2010, agarwal2013, hazan2014}.
More recent works exploit higher-order smoothness to improve sample 
complexity \citep{akhavan2020, novitskii2021, yu2024arxiv}, but all characterize worst-case performance over a function class rather than rates depending on the full Hessian spectrum of individual instances.
In comparison, the present work extends beyond the minimax formulation and establishes universal optimality over general local Hessian instances.
\textbf{(ii) Instance-dependent rates.}
Instance-dependent rates are a well-studied concept in bandit and online learning, where problem difficulty is characterized by suboptimality gaps or other instance-specific quantities. 
Classical work established gap-dependent logarithmic regret lower bounds and finite-time algorithms matching these bounds~\citep{LAI19854, auer2002finite}; see also \citet{bubeck2012regret} for a comprehensive treatment.
Beyond standard multi-armed bandits, instance-dependent analyses have also been developed for structured and combinatorial action spaces~\citep{combes2015, combes2017minimal, zimmert2019}, and cascading bandits~\citep{kveton2015cascading, zhong2021thompson}.
\citet{yu2023} introduced an information-theoretic framework for Hessian-dependent instance-dependent rates in the continuous zeroth-order setting for quadratic loss functions. 
The present work extends significantly beyond the quadratic case to general second-order smooth strongly convex functions and tightly characterizes 
the optimal Hessian-dependent sample complexity.
\textbf{(iii) Sampling geometries.}
Isotropic sampling on hyperspheres \citep{agarwal2010, shamir2017} 
and non-isotropic or convex-body sampling geometries \citep{yu2024arxiv, abernethy2009} both operate within a single 
convex support and therefore cannot decouple the estimation difficulty across eigendirections; entry-wise sampling \citep{blum1954, dai2015} avoids this coupling by operating along coordinate axes, but incurs prohibitive sample complexity.
Our analysis formalizes this tradeoff, showing that single-convex-support methods share a fundamental $H_{\min}$ bottleneck while fully entry-wise sampling is overly sample-inefficient.
\paragraph{Notations.}
In accordance with the conventions of machine learning theory, we denote the Hessian of a function \(f\) at a point \(x\) as \(\nabla^2 f(x)\). The parameters for smoothness and strong convexity are represented by \(\rho\) and \(M\), respectively, as formally defined in our assumptions. We utilize \(\|\cdot\|_2\) to signify the vector \(\ell_2\) norm and \(\|\cdot\|_{\mathrm{F}}\) for the matrix Frobenius norm. We let \(H \triangleq \nabla^2 f(x^\star)\) represent the Hessian at the global minimizer \(x^\star\). Finally, we employ conventional notations (i.e., \(O\), \(\Omega\)) to describe regret bounds concerning the total number of samples, denoted by \(T\).

\section{Problem Formulation} \label{sec2}
We consider an optimization setting where an algorithm $\mathcal{A}$ interacts with an unknown objective $f$ over \(T\) iterations. In each round \(t\in[T]:=\{1,\dots,T\}\), the algorithm selects \(x_t\in\mathbb{R}^d\) and observes
\begin{equation*}
    y_t = f(x_t) + w_t,
\end{equation*}
where the noises \(\{w_t\}_{t=1}^T\) are independent,    mean zero, and with bounded variances, i.e., \(\mathbb{E}[w_t \mid \{(x_\tau,y_\tau)\}_{\tau<t}, x_t]=0\) and \(\text{Var}[w_t | \{(x_\tau, y_\tau)\}_{\tau<t}, x_t] \le 1\). For simplicity, we additionally assume sub-Gaussianity of the noise. However, this assumption is needed only in the bootstrapping stage of our algorithm and 
can be removed with more elaborated designs in \cite{yu2024arxiv}.

We assume the algorithm \(\mathcal{A}\) can be adaptive; formally, the choice of each \(x_t\) can be based on the entire history of prior observations \(\{(x_\tau, y_\tau)\}_{\tau<t}\).
Our analysis focuses on a standard class of second-order smooth,
strongly convex functions with well-behaved local geometry. 
These assumptions are standard in smooth strongly convex optimization~\citep{boyd2004} and have been adopted in prior zeroth-order works under higher-order smoothness~\citep{akhavan2020, yu2024arxiv}. 
In particular, we assume the Hessian Lipschitz continuity in the Frobenius norm (Assumption~\ref{ass:lipschitz-hessian}).  
For this function class, \citet{yu2024arxiv} established the tight characterization on the minimax simple regret, which provides a baseline for our instance-dependent analysis.
\begin{assumption}[Lipschitz Hessian]\label{ass:lipschitz-hessian}
There exists a constant \(\rho \in (0, +\infty)\) such that for all \(x, x' \in \mathbb{R}^d\), the Hessian of \(f\) is $\rho$-Lipschitz 
with respect to the Frobenius norm:
    \[ \|\nabla^2 f(x) - \nabla^2 f(x')\|_{\mathrm{F}} \le \rho \|x' - x\|_2. \]
\end{assumption}

\begin{assumption}[Strong convexity]\label{ass:strong-convex}
There exists a constant \(M \in (0, +\infty)\) such that for any \(x \in \mathbb{R}^d\), the minimum eigenvalue of the Hessian \(\nabla^2 f(x)\) is greater than 
\(M\). Formally, \(\nabla^2 f(x) \succeq M I\).
\end{assumption}

\begin{assumption}[Bounded distance to optimum]\label{ass:bounded-opt}
We assume the unique global minimizer \(x^\star\) of the function \(f\) is located within a ball of a known radius \(R > 0\) from the origin, i.e., \(\|x^\star\|_2 \le R\). 
\end{assumption}


Our goal is to go beyond the worst-case minimax perspective and exploit instance-dependent rates that reflect the full spectral geometry of the Hessian at the global minimizer.
While the classical minimax rate over the full class $\mathcal{F}$ characterizes the hardest instance \citep{yu2024arxiv}, it does not distinguish between instances whose Hessian spectra differ substantially. 
To capture this finer structure, we introduce the following. Let $H$ be a positive definite matrix, and let $\mathcal{F}_H$ denote the subclass of all $f \in \mathcal{F}$ satisfying $\nabla^2 f(x^\star) = H$. The instance-dependent difficulty is then captured by the minimax simple regret over the subclass $\mathcal{F}_H$:
\begin{equation*} 
    \mathcal{R}(T ; H) := \inf_{\mathcal{A}} \sup_{f \in \mathcal{F}_H} \mathbb{E} [f ({x}_T) - f(x^\star)].
\end{equation*}
By fixing $\nabla^2 f(x^\star) = H$, the subclass $\mathcal{F}_H$ isolates the effect of spectral heterogeneity on sample complexity.
Here, optimality is understood in the instance-dependent sense of $\mathcal{R}(T; H)$, rather than solely in terms of the dependence on $d$ and $T$. 
Under this formulation, single-convex-support schemes remain limited by $H_{\min}$, whereas we aim for designs that  exploit the full spectrum of $H$.
We further aim for a universal algorithm that matches the rate of $\mathcal{R}(T; H)$ simultaneously across all instances without prior knowledge of $H$.
\section{Main Results}
We first show that SGE enables a zeroth-order algorithm to achieve the following Hessian-dependent asymptotic bound on simple regret without prior knowledge of $H$.
\begin{theorem}[Achievability of Spectrally Grouped Estimator]
\label{thm:upper_bound}
There exists an algorithm $\mathcal{A}$ that does not depend on the parameter $H$ and achieves the following simple regret guarantees 
over all classes $\mathcal{F}_H$
\begin{align*}
   \limsup_{T\rightarrow\infty} \sup_{f\in\mathcal{F}_H} \mathbb{E}[f(x_T)-f(x^\star)] \cdot T^{\frac{2}{3}} \le R(H) \triangleq C \cdot {\rho^{\frac{2}{3}}}\left(\sum_{k=0}^{\lfloor\log_2(H_{\max}/M)\rfloor} \left(\frac{d_k}{M \cdot 2^k}\right)^{\frac{3}{5}}\right)^{\frac{5}{3}},
\end{align*}
where 
\(C\) is a universal constant, \(H_{\max}\) is the largest eigenvalue of $H$, and \(d_k\) is the number of eigenvalues, counting multiplicities, in the interval \([M \cdot 2^k, M \cdot 2^{k+1})\). 
\end{theorem}

The achievability result above relies on the estimator-level guarantee of SGE.
The following theorem characterizes this guarantee through its $\widehat H^{-1}$-risk, which gives rise to the spectral dependence in \cref{thm:upper_bound}.
\begin{theorem}[$\hat{H}^{-1}$-Risk Characterization]
\label{thm:upper_bound_g}
For any positive-definite matrix $\hat{H}$ and any point $\vct x_{\textup{B}}$, there exists a gradient estimation algorithm that uses $n$ samples and returns a gradient estimate $\hat{\vct g}$ such that for all $n$ greater than a threshold $n_{\textup{th}}\leq 4d$, the following holds uniformly over all function $f$ that satisfy the Lipschitz Hessian condition
\begin{align*}
  \mathbb{E} \Big[ (\hat{\vct g} - \nabla f(\vct x_{\textup{B}}))^{\intercal} 
  \hat{H}^{-1} (\hat{\vct g}- \nabla f(\vct x_{\textup{B}})) \Big] 
  &\leq C \cdot \frac{\rho^{\frac{2}{3}}}{{n^{\frac{2}{3}}} }
  \left(\sum_{k=0}^{\lfloor\log_2(\hat{H}_{\max}/\hat{H}_{\min})\rfloor} 
  \left(\frac{\hat{d}_k}{\hat{H}_{\min} \cdot 2^k}\right)^{\frac{3}{5}}
  \right)^{\frac{5}{3}} \\
  &\quad \cdot \left(1+||\nabla f(\vct x_{\textup{B}})||_2^2
  \left(\frac{1}{n\rho^2}\right)^{\frac{1}{3}}\right),
\end{align*}
where \(C\) is a universal constant, \(\hat{H}_{\max}, \hat{H}_{\min}\) are the largest and smallest eigenvalues of $\hat{H}$, and \(\hat{d}_k\) is the number of eigenvalues in the interval \([\hat{H}_{\min} \cdot 2^k, \hat{H}_{\min} \cdot 2^{k+1})\). 
\end{theorem}

Finally, we establish a matching lower bound, showing that the rate 
in \cref{thm:upper_bound} is optimal. 
\begin{theorem}[Optimality] 
\label{thm:lower_bound}
There exists a universal constant $c>0$, such that for all \(H\), the following inequality holds when the additive noise variables $w_t$ are i.i.d. standard Gaussian. 
\[
\liminf_{T\rightarrow\infty} \mathcal{R}(T ; H) \cdot T^{\frac{2}{3}}\geq c R(H).
\]\end{theorem}

Together, \cref{thm:upper_bound,thm:lower_bound} characterize the asymptotic instance-dependent regret over each fixed-Hessian subclass $\mathcal{F}_H$ under \cref{ass:lipschitz-hessian}-\cref{ass:bounded-opt}. The upper bound assumes known $\rho$, $M$, and $R$ but not $H$, whereas the lower bound holds even when $\rho$, $M$, $R$, and $H$ are all known to the algorithm.
The former allows bounded-variance noise (with sub-Gaussianity used only in the bootstrapping stage), while the latter assumes i.i.d. standard Gaussian noise.

\section{Proof of Main results}
We present the proofs of the three main theorems. For \cref{thm:upper_bound}, the analysis follows the two-stage structure of \cref{alg:_main}. By \cref{prop:bootstrapping_guarantee}, the bootstrapping stage first produces a sufficiently accurate preliminary estimate, after which Hessian estimation and GroupedEst provide the estimates used in the clipped Newton refinement, with the latter characterized by \cref{thm:upper_bound_g}. \Cref{pp:ptech1} then combines these guarantees into a simple-regret bound. Finally, a stability argument relates the $\hat H$-dependent factor to its $H$-dependent counterpart, yielding the rate in \cref{thm:upper_bound}.

\subsection{Algorithm Overview}

Our proposed algorithm follows a two-stage structure (see Algorithm \ref{alg:_main}). First, a bootstrapping function returns a preliminary estimate $\vct{x}_{\textup{B}} $ of the global minimizer. This stage is required to produce a point $x_B$ satisfying
$\mathbb{E}\!\left[\|\nabla
f(x_B)\|_2^3\right]=o(T^{-2/3})$,
so that the gradient-dependent remainder terms in the second stage are lower-order. Such a guarantee is provided by \cref{prop:bootstrapping_guarantee}. Then, a refinement stage performs a gradient-clipped Newton step based on the gradient and Hessian estimators $\hat{\vct g}$ and $\hat{H}$. The resulting simple regret depends on the quality of these individual steps, as characterized in the following proposition and proved in Section \ref{app:pp_ptech1}. 

\begin{algorithm}[tb]
   \caption{Achievability Framework for \cref{thm:upper_bound}}
   \label{alg:_main}
\begin{algorithmic}
   \STATE {\bfseries Input:} $T, \rho, M$
   \STATE Let $n_{\textup{B}}=n_{\textup{H}}=n_{\textup{G}}=\lfloor (T-1)/3\rfloor$ \hfill// Assign a constant fraction of samples to each routine
   \STATE Let $\vct{x}_{\textup{B}}= \text{Bootstrapping}(n_{\textup{B}},\rho, M)$ \hfill// Bootstrapping stage\\
    \STATE Let $\hat{H} = \textup{HessianEst}\!\left(\vct{x}_{\textup{B}},\, n_{\textup{H}} \right)$ \hfill// Hessian Estimation; see \cref{alg:hessian_est} in \cref{app:hes}
   \STATE Let $\hat{\vct g}=\text{GroupedEst}(\vct{x}_{\textup{B}},n_{\textup{G}})$ \hfill// Gradient Estimation; see \cref{alg:groupedest} in \cref{sec:5.2}
   \STATE Let scaling factor $\alpha = \max\left\{ 1, \frac{\rho}{M^{3/2}} \sqrt{\hat{\vct g}^\intercal \hat{H}^{-1} \hat{\vct g}} \right\}$, and 
    $\vct r = -\frac{1}{\alpha} \hat{H}^{-1}\hat{\vct g}$ \hfill // Clipped Newton
   \STATE {\bfseries Return} $\vct x = \vct{x}_{\textup{B}}+\vct r$
\end{algorithmic}
\end{algorithm}

\begin{proposition}\label{pp:ptech1} 
Consider any function $f$ that satisfies strong convexity and Lipschitz Hessian conditions. If $\vct x$ is generated by the final stage of Algorithm \ref{alg:_main} conditioned on any fixed
$\vct x_\textup{B}$ 
and any 
symmetric $\hat{H}$ with all eigenvalues lower bounded by $M$, then
\begin{align}
  f(\vct x)- f^* &\leq \left(\hat{\vct g}- \nabla f(\vct x_{\textup{B}})\right)^{\intercal}\hat{H}^{-1}\left(\hat{\vct g}- \nabla f(\vct x_{\textup{B}})\right) \cdot \left(1+\frac{\epsilon_{H}}{M}\right) + 2 \frac{\epsilon_{H} ||\nabla f(\vct x_\textup{B})||_{2}^2}{M^2} \nonumber\\
  &\quad + \left(6+\frac{\epsilon_H}{M}\right)\frac{\rho ||\nabla f(\vct x_{\textup{B}})||_2^3}{M^{{3}}},
\end{align}
where
$\hat{\vct x}\triangleq \vct x_\textup{B}-
\hat{H}^{-1}\nabla f(\vct x_\textup{B})$, $\epsilon_{H}\triangleq ||\hat{H}-\nabla^2 f(\vct x_\textup{B})||_{\textup{F}}$, and $\hat{f}(\vct x)$ denote the quadratic approximation $\frac{1}{2} (\vct x- \hat{\vct x})^{\intercal}\hat{H}(\vct x- \hat{\vct x})$. 
\end{proposition}
The above proposition characterizes the simple regret in terms 
of the gradient estimation error the Hessian estimation error, and the gradient norm at 
$x_B$. The following result 
provides 
the guarantee on the latter quantity.

\begin{proposition}[Bootstrapping Guarantees on Gradient Norm \citep{yu2024arxiv}]
\label{prop:bootstrapping_guarantee}
There exists a bootstrapping algorithm, such that the point $x_B$ it returns after $T$ samples satisfies the following condition uniformly for all 
 function $f$ that satisfies assumptions \cref{ass:lipschitz-hessian} - \cref{ass:bounded-opt}. 
 \begin{equation}
    \mathbb{E}\!\left[ \big\| \nabla f(x_B) \big\|^3 \right] \;=\; o(T^{-2/3}).
    \label{eq:grad_norm_guarantee}
\end{equation}
\end{proposition}
Specifically, the bootstrapping stage is designed to produce a point $x_B$ 
sufficiently close to $x^*$, so that the gradient-dependent 
remainder terms 
are lower-order. 
This is achieved via an algorithm of \citep{yu2024arxiv}, which 
performs a non-isotropic normalization of the Newton update, enabling the gradient norm guarantee required  by our analysis. 

The Hessian estimation error is controlled separately by \cref{cor:LemmaA}. In particular, the Hessian estimate $\hat{H}$ in \Cref{alg:_main} satisfies
\[
\mathbb{E}\!\left[
\left\|\hat{H}-\nabla^2 f(\vct{x}_{\textup{B}})\right\|_F
\right]
=
O\!\left(
d^{4/3}\rho^{2/3}n_{\textup{H}}^{-1/6}
\right).
\]


\subsection{Proof of \cref{thm:upper_bound_g}} 
\label{sec:5.2}

To minimize the gradient
estimation error, we proposed an algorithm that samples the objective function on a union of spherical sections (see Algorithm \ref{alg:groupedest}). Specifically, we partition the coordinates under the eigenbasis of $\hat{H}$ into groups according to their associated eigenvalues, and within each group we jointly estimate the corresponding gradient components by isotropic sampling on  a spherical section. 

By decoupling the measurements across groups, the algorithm avoids dependence on the smallest eigenvalue $\hat H_{\min}$ in the global factor of the
achieved $\hat{H}^{-1}$ error. 
At the same time, the joint spherical estimation within each group yields a better bias-variance tradeoff than fully entrywise methods. 
 %

The key step in the proof of Theorem~\ref{thm:upper_bound_g} is to first decompose and derive the $\hat{H}^{-1}$-risk under a general allocation of samples across spectral groups. Optimizing this allocation yields the sample allocation of $n_i$ in Algorithm \ref{alg:groupedest}, 
and substituting this choice gives the rate stated in \cref{thm:upper_bound_g}. We refer readers to
\cref{app:pt2} for the detailed proof.


We remark that, independent of the proof of \cref{thm:upper_bound}--\cref{thm:lower_bound}, the $\hat{H}^{-1}$-risk bound in \cref{thm:upper_bound_g} is in fact order-optimal in the regime of $\|\nabla f(\vct x_{\mathrm B})\|\!\to\!0$ and $n\!\to\!\infty$: no gradient estimator can achieve a strictly better $\hat{H}^{-1}$-risk in this regime. The formal statement and proof of this optimality are given in \cref{app:gradient_optimality}.
Crucially, we also establish a modified version of the estimator that maintains this optimality beyond the small-gradient regime.
 
\begin{algorithm}[tb]
   \caption{GroupedEst}
   \label{alg:groupedest}
\begin{algorithmic}
   \STATE {\bfseries Input:} $\vct x_B, \hat{H}, n$ \hfill \quad // $\vct x_B$: query point; $\hat{H}$: Hessian estimate; $n$: number of samples. Return $\hat{g}$ as an estimator of $\nabla f(\vct x_B)$
   \STATE Let $\hat{H}_1,\dots,\hat{H}_d$ be the eigenvalues of $\hat{H}$, and let $\vct e_1,\dots,\vct e_d$ be an associated eigenbasis.
   \STATE Let $\hat{H}_{\min} = \min_j \hat{H}_j$ and $\hat{H}_{\max} = \max_j \hat{H}_j$.
   \STATE Partition indices into groups $G_i$ for  $i=0, 1,\dots,\lfloor\log_2(\hat{H}_{\max}/\hat{H}_{\min})\rfloor$:
   \STATE$G_i \,=\, \{\,k \mid \hat{H}_k \in [\hat{H}_{\min} \cdot 2^{i},\, \hat{H}_{\min} \cdot 2^{i+1})\,\}$
   \STATE
   \STATE Set $d_i = |G_i|$ and $c_i=d_i/\left(\hat{H}_{\min} 2^i\right)$.
    Set $n_i = \left\lceil (n-2d) \cdot \frac{c_i^{3/5}}{2\sum_j {c_j^{3/5}}} \right\rceil$.
   \STATE
   \FORALL{$G_i \neq \varnothing$}
       \STATE Compute the estimate $\hat{g}_i$ of the gradient component within the subspace spanned by $\{\vct e_k\}_{k\in G_i}$ using the spherical estimator with $2n_i$ samples and radius $r_i=d_i^\frac{1}{2}n_i^{-\frac{1}{6}}\rho^{-\frac{1}{3}}$.
       \hfill// see \cref{alg:spherical_gradest} in \cref{appendix:grest}
   \ENDFOR
   \STATE
   \STATE {\bfseries Return} $\hat{g} \leftarrow \sum_{i=1}^I \hat{g}_i$ 
\end{algorithmic}
\end{algorithm}

\subsection{Proof of \cref{thm:upper_bound}}\label{sec: pt1}
According to the earlier analysis, the gradient estimation guarantee provided by \cref{thm:upper_bound_g} implies the following achievability result for Algorithm \ref{alg:_main} when $T$ is sufficiently large. 
\begin{align}\label{eq:pt1_main}
  \mathbb{E}[f(\vct x)- f^*] &\leq \mathbb{E}\Bigg[ C \cdot \frac{\rho^{\frac{2}{3}}}{{T^{\frac{2}{3}}} } \left(\sum_{k=0}^{\lfloor\log_2(\hat{H}_{\max}/\hat{H}_{\min})\rfloor} \left(\frac{\hat{d}_k}{\hat{H}_{\min} \cdot 2^k}\right)^{\frac{3}{5}}\right)^{\frac{5}{3}} \nonumber\\
  &\quad \cdot \left(1+\frac{\|\nabla f(\vct x_{\textup{B}})\|_2^2}{\left({n\rho^2}\right)^{\frac{1}{3}}}\right)\left(1+\frac{\epsilon_{H}}{M}\right) + 2 \frac{\epsilon_{H} \|\nabla f(\vct x_\textup{B})\|_{2}^2}{M^2} \nonumber\\
  &\quad + \left(6+\frac{\epsilon_H}{M}\right)\frac{\rho \|\nabla f(\vct x_{\textup{B}})\|_{2}^3}{M^{{3}}}\Bigg].
\end{align}
Note that in the regime of $ \epsilon_{{H}}$ and $||\nabla f(\vct x_{\textup{B}})||_2 \rightarrow 0$, the  bound above matches the rate in \cref{thm:upper_bound} up to the $\hat{H}$-dependent factor. Since the corresponding factors coincide when $\hat H=H$ and $H_{\min}=M$, a crucial step in our proof is to show that this factor is stable under our choice of the Hessian estimator (even though their constituent terms are not), 
 and that the extra  $\left(1+\epsilon_{H}/M\right)$ multiplier does not induce 
higher-order dependence. We present the proof details in \cref{app:pt1}, as well as the 
convergence guarantees for the $ \epsilon_{{H}}$ and $||\nabla f(\vct x_{\textup{B}})||_2$ dependent terms. 

\subsection{Proof of \cref{thm:lower_bound}}


We first review an elementary one-dimensional class of hard instances, then explain how to lift this scalar construction to higher dimensions and adapt it to the local Hessian geometry at the global minimizer, to yield converse rates that match the achievability guarantees of the proposed gradient estimator.

\subsubsection{A One-Dimensional Hard Instance}

As a basic building block, our hard instances are constructed with the following function. 
\begin{align*} g(x)= \begin{cases} 
\cos 2x-1&~ \textup{ if } x\in\left(-{2\pi},-\pi\right]\\ \frac{1}{2}\left(\cos x+1\right) &~ \textup{ if } x\in \left(-{\pi}, {\pi} \right] \\  
 0 &~ \textup{otherwise}.
\end{cases}
\end{align*}
The key properties we reply on of the above function are that it has zero total integral, is nonzero only on a bounded interval, and is sufficiently smooth in the sense that its second derivative is Lipschitz continuous with a universal constant.

For any fixed parameters $x_0, h>0$, the above function can be used to construct a pair of univariate functions, which can be viewed as a choice of hard-instance functions in the 1D special case, whose global minimizers are (orderwise) separated by $\rho x_0^2/h$, while satisfying a $\rho$-Lipschitz Hessian condition.
\begin{equation*}
f_s(x;x_0) = hx^2 + \tfrac{1}{48}\,\rho x_0^3
\int_{-\pi}^{sx/x_0} g(z)\,dz, \quad s\in\{\pm1\}.
\end{equation*}

\label{sec:proof_thm_lower}
\begin{wrapfigure}{r}{0.48\columnwidth}
  \vspace{-4pt}
  \centering
  \includegraphics[width=0.46\columnwidth]{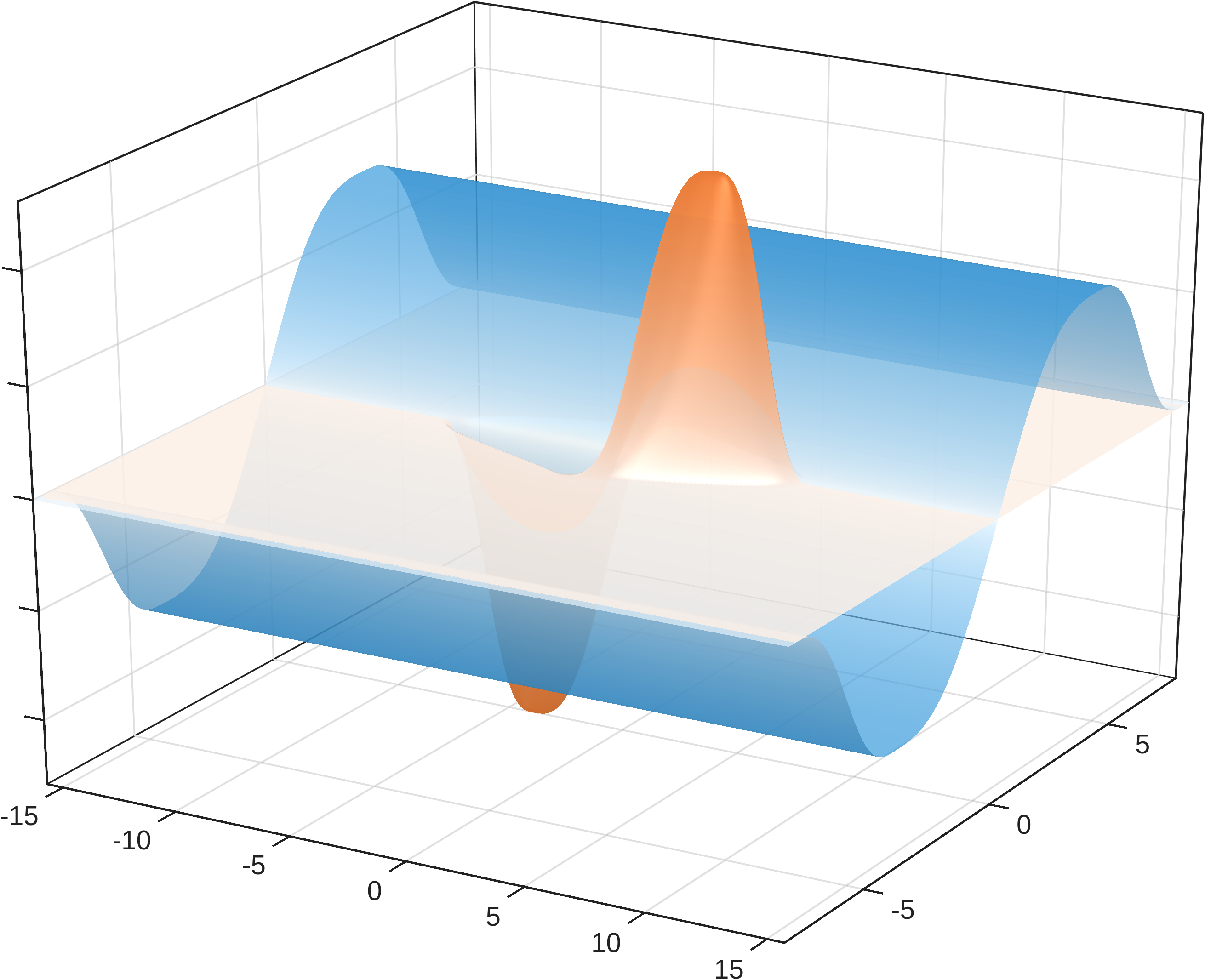}
  \caption{An illustration of the hard instance function $f$ in \cref{thm:lower_bound}, plotted along a representative direction as a projected view of the high-dimensional construction. 
  The red and blue curves correspond to two candidate modulation functions that differ only in the location of the global minimizer; distinguishing between them is required to achieve estimation error below a given threshold.}
  \label{fig:hard_instance}
  \vspace{-16pt}
\end{wrapfigure}

\subsubsection{{A Dyadic Hessian-Adapted Construction}}\label{subsec:dyadic_lower}
To prove the needed lower bound, we generalize the construction of the above $f_s$ to multivariate functions, which 
 map the task of estimating the global minimizer to a sequence of binary decision problems with a tension over shared sampling resources. 
 
 To illustrate the proof idea, we first consider the special case of the function subclasses $\mathcal{F}_H$ defined by hessian parameters $H$ with a unique minimum eigenvalue $H_0>M$, and the rest of the eigenvalues given by $H_k=H_0\cdot 2^k$, each with a multiplicity of $d_k$. In this special case, we further assume that $d_k|d_{k+1}$, where we define $d_0=1$.  
The proof details and the proof of the general case are 
in Appendix \ref{app:pt3}.  

 To simplify the presentation of the construction, we introduce the following notation to represent the input $x$. Under the eigenbasis of $H$, we denote the entries of the input $x$ that corresponds to eigenvalue $H_{k}$ by $x_{k,0},...,x_{k,d_k-1}$. Due to the divisibility assumption of $d_k|d_{k+1}$, there exists a partition of the entries $\{0,1,...,d_{j}-1\}$ into $d_i$ subsets of equal size  for any 
 $0\leq i\leq j\leq \log_2 (H_{\max}/H_0)$ (e.g., by congruence), and we denote them by $\{\mathcal{I}_{(i,j),\ell}\}_{\ell\in\{0,1,...,d_{i}-1\}}$. 
 Furthermore, by transitivity of inclusion, we can fix an arbitrary choice of such partitions 
 such that $\mathcal{I}_{(j,k),m}\subseteq \mathcal{I}_{(i,k),\ell}$ for all 
 $m\in \mathcal{I}_{(i,j),\ell}$.           

Our constructed function class is parameterized with  binary indicators $s_{k,\ell}\in\{\pm 1\}$, where the integer indices range over  
$0\leq k\leq \log_2 (H_{\max}/H_0)$, $0\leq \ell \leq d_{k}-1$. The function is in the following general form 
\begin{align}
f(x)
&= \frac{1}{2} x^{\intercal} \tilde H x
+ \sum_{j=0}^{\log_2 \left(\frac{H_{\max}}{H_0}\right)}
  \sum_{\ell=0}^{d_j-1}
  \tilde f_{s_{j,\ell}}\!\left(x_{j,\ell}; \, \phi_{j,\ell}(x)\right),
\label{eq:function-class}
\end{align}
where the base function $\tilde f_s$ is given by
\begin{align*} \tilde{f}_s(y; y_0)= \frac{\rho y_0^3}{C} \int_{0}^{{sy}/{y_0}} g(z)dz, 
\end{align*}
the modulation term $\phi_{j,\ell}(x)$ is defined as
\[
  \phi_{j,\ell}(x) := r_j \cos^2 \Bigg( \min \Bigg\{ \frac{1}{r_j} \cdot \sqrt{ \sum_{k>j} \sum_{m \in \mathcal{I}_{(j,k),\ell}} \frac{x_{k,m}^2}{ 2^{\frac{k-j}{5}} \left(\frac{d_k}{d_j}\right)^{\frac{1}{2}} } }, \frac{\pi}{2} \Bigg\} \Bigg),
\]
the scale parameters are chosen as 
and $r_k=\rho^{-1/3} t_k^{-1/6} $, $t_k=\frac{(d_k/H_k)^{\frac{3}{5}}T}{\sum_j(d_j/H_j)^{\frac{3}{5}}}$, $\tilde H$ is a fixed positive definite matrix to be designed to match the Hessian condition at the global minimum, and $C<258000$ is a sufficiently large universal constant to ensure the required smoothness condition.

The modulation term $\phi_{j,\ell}(x)$ couples the perturbation associated with group $j$ to a weighted magnitude of the coordinates in higher spectral groups. As this quantity increases, $\phi_{j,\ell}(x)$ decreases and reduces the effective scale of the corresponding perturbation. This coupling limits how much a single query can reveal about the perturbations across spectral groups, creating the resource-allocation tradeoff formalized by the dual condition in \cref{App:sub_dual}. The representative slice in \cref{fig:hard_instance} illustrates this modulation for two candidate perturbations associated with different global minimizers.

The existence of matrix $\tilde{H}$ for $f\in\mathcal{F}_H$ for all choices of $s$ parameters is proved by proving the contractiveness of a function $U(\tilde{H}):=\tilde{H}+H-\nabla^2 f(x^*_{\tilde{H}})$, which is a self-map within a neighborhood of $H$, where $x^*_{\tilde{H}}$ is a global minimizer of $f$. By the unique fixed point principle, the existence of the unique fixed point $\tilde{H}$ such that $U(\tilde{H})=\tilde{H}$ implies the required Hessian condition. We refer readers to appendix \ref{app:existence_H} for proof details.  

To provide a rigorous lower bound of the simple regret over the above hard-instance class, we  present a quadratic-approximation-based lower bound on the simple regret to show the cost is fundamentally characterized by the estimation of the binary $s_{j,\ell}$ indicators. 
Specifically, to lower bound the sample complexities worst case, we consider the Bayes setting where all entries of $\vct s$ are i.i.d. uniformly random. 
Note that Bayes-averaged regret provide a lower bound to the achieved regret in the worst case over the choice of function $f$, we only need to show that under this uniform prior, the expected simple regret achieve by any algorithm is lower bounded by the rate stated in Theorem \ref{thm:lower_bound}.  Let $p_{j, \ell}$ denote the posterior distribution of $s_{j,\ell}=0$ conditioned on the history from first $T-1$ rounds. 
A quadratic characterization of the objective function $f$ implies that the following inequality holds for sufficiently large $T$ (see Appendix \ref{app:q_approx} for details). 
\begin{align}
E[f(x_T)]-f^* \geq \sum_{{j,\ell}} \frac{\rho^2 r_j^4}{C^2 H_j}\,
\mathbb{E}\left[2p_{j,\ell}(1-p_{j,\ell})-\frac{1}{16}\right].\label{ineq:quad_main}
\end{align}
Note that individually, we have the following bound under the Gaussian noise condition, which can be derived from a standard KL-divergence-based approach (e.g., see proofs in \cite{yu2023}), 
\begin{align*}
\mathbb{E}[p_{j,\ell}(1-p_{j,\ell})]\geq \frac{1}{4}\mathbb{E}\left[1- \sum_{t=1}^{T-1}\left(\tilde f_{s_{j,\ell}}\!\left(x_{t;j,\ell}; \, \phi_{j,\ell}(x_t)\right)\right)^2\right], 
\end{align*}
where $x_{t;j,\ell}$ denotes the entry of the action $x_t$ at round $t$ with index $(j,\ell)$.
This immediately implies a tension of resource allocation among sampling these individual entries emerges, 
similar to the quadratic case in \cite{yu2023}, where to obtain a better estimate of any $s_{j,\ell}$, we want to sample at points where the absolute values of $ \tilde f_{s_{j,\ell}}\!\left(x_{t;j,\ell}; \, \phi_{j,\ell}(x_t)\right)$ is larger, while these amplitudes are not maximized at the same points across different $j$ indices. 

However, the following dual condition can be found, which holds for sufficiently large $C$, to imply a needed uniform bound. We provide a proof in Appendix \ref{App:sub_dual} 
\begin{align*}
T\sum_{{j,\ell}} \frac{\rho^2 r_j^4}{H_j}\,
 \left(\tilde f_{s_{j,\ell}}\!\left(x_{j,\ell}; \, \phi_{j,\ell}(x)\right)\right)^2\leq \sum_{{j,\ell}} \frac{\rho^2 r_j^4}{2H_j}. 
\end{align*}
  This condition essentially states that on average there is no allocation that can learn this hard instance class beyond reducing the regret more than a constant factor compared to a random guess.

  Formally, by applying this dual condition to the earlier derived inequalities, we have that,
\[
  E[f(x_T)]-f^* \geq \sum_{{j,\ell}} \frac{\rho^2 r_j^4}{8C^2 H_j} \geq \frac{\rho^{\frac{2}{3}}}{8C^2T^{\frac{2}{3}}}\left(\sum_j \left(\frac{d_j}{H_j}\right)^{\frac{3}{5}}\right)^{\frac{5}{3}},
\]
which proves the needed lower bounded for this special class of $H$ with integer division properties. The proof details and extensions to the general Hessian conditions are provided in Appendix \ref{app:pt3}.



\section{Conclusion and Future Work}
We established a new gradient estimator for stochastic zeroth-order optimization, named Spectrally Grouped Estimator, 
and utilized it to achieve orderwise improvements on Hessian-dependent rates compared to conventional convex-support sampled methods.  
We also established a matching lower bound, thereby proving the universal optimality of our proposed estimator and conclusively addressing the open conjecture regarding its efficiency. 
While 
our focus was on tight characterization 
%
of asymptotic rates, improved characterization for the non-asymptotic regime (e.g., through an improved analysis of $n_{\textup{th}}$) 
, together with a systematic finite-sample evaluation in controlled nonquadratic settings,
remains future work. 
Additionally, the present analysis relies on strong convexity in essential steps, including initialization and bootstrapping into the local regime where the second-order analysis applies. 
Extending the framework beyond strongly convex objectives would require substantial new techniques and remains an important direction for future work.

\section*{Acknowledgements and Disclosures}
JDL acknowledges support of NSF IIS 2107304, NSF CCF 2212262, NSF CAREER Award 2540142, NSF 2546544, NSF CCF 2019844 and ONR N00014-24-1-2639. This material is based upon work supported by the U.S. National Science Foundation under Cooperative Agreement No. 2433450. Q. Yu acknowledges the support of a UC faculty research grant.

\bibliographystyle{plainnat}
\bibliography{sample}
\clearpage
\appendix

\section{Analysis for baseline gradient estimators}
\label{appendix:grest}
In this appendix, we provide a detailed analysis of the three baseline zeroth-order gradient estimators. 
For each estimator, we present its algorithm block and a theorem stating its performance in terms of the {$\hat{H}^{-1}$-Risk}, which leads to tight worst-case simple-regret guarantees following the steps in \cref{sec: pt1}.
This analysis serves to precisely characterize their limitations and formally establish the shared performance bottleneck that motivates our main algorithm.

\subsection{Spherical sampling}\label{app:sphere}
The spherical gradient estimator is a foundational and widely-used technique in zeroth-order optimization~\citep{agarwal2010, ghadimi2013,shamir2017,akhavan2020}, relying on isotropic sampling along random directions drawn from the unit hypersphere. To characterize its performance in the $\hat{H}^{-1}$ norm, we first prove the following preliminary result. 


\begin{proposition}\label{prop:sphe}
    For any fixed $x$, $r$, $n$, the estimator $\hat{g}$ returned by SphericalGradEst satisfies the following inequality for any unit vector $\vct{e}$.
\begin{equation}\label{ineq:appa11}
  \textup{Var}\Big[ \hat{g} \cdot \vct e \Big] \le \frac{6}{\lfloor n /2 \rfloor}\|\nabla f({x})\|_2^2 +\frac{d}{18\lfloor n /2 \rfloor}\left(\rho r^2 \right)^2 +\frac{d}{2\lfloor n /2 \rfloor r^2}.
\end{equation}
\end{proposition}
\begin{proof}
We first consider each $g_k$'s contribution to the variance. For clarity, let $w_+$, $w_-$ denote two independent samples of additive noises. 
\begin{align*}
  \mathrm{Var}\Big[ g_k \cdot \vct e \Big]
  &= \mathbb{E}_{\substack{\boldsymbol{u}\sim\textup{Unif}(S^{d-1}),\\ w_+,w_-}}\Bigg[ \left(\frac{d}{2r}\right)^2 (\vct u\cdot \vct e)^2 \cdot \Big( f(\boldsymbol{x}+r\boldsymbol{u}) -f(\boldsymbol{x}-r\boldsymbol{u}) +w_+ -w_- \Big)^2 \Bigg] \\
  &\leq \frac{d}{4r^2}\mathbb{E}_{\boldsymbol{u}\sim\textup{Unif}(S^{d-1})}\Bigg[d\Big(f(\boldsymbol{x}+r\boldsymbol{u}) -f(\boldsymbol{x}-r\boldsymbol{u}) \Big)^2(\vct u\cdot \vct e)^2+2\Bigg].
\end{align*}
Note that by Lipschitz Hessian condition, $|f(\boldsymbol{x}+r\boldsymbol{u})-f(\boldsymbol{x}-r\boldsymbol{u})|\leq |2r \nabla f({x})\cdot \vct u|+ \frac{1}{3}\rho r^3$. The first term above can be bounded by the AM-GM inequality. 
\begin{align*}
  \textup{Var}\Big[ g_k \cdot \vct e \Big]
  &\leq \frac{d^2}{2}\mathbb{E}_{\boldsymbol{u}\sim\textup{Unif}(S^{d-1})}\Bigg[ \bigg( 4\big(\nabla f({x})\cdot \vct u \big)^2 + \left(\frac{1}{3}\rho r^2\right)^2 \bigg)(\vct u\cdot \vct e)^2\Bigg]+\frac{d}{2r^2}\\
  &\leq 6 ||\nabla f({x})||_2^2+ \frac{d}{18 }\left(\rho r^2 \right)^2+\frac{d}{2 r^2}.
\end{align*}
Then, the proposition is proved by incorporating the contributions from all iterations. 
\end{proof}
\begin{algorithm}[tb]
   \caption{SphericalGradEst \citep{shamir2017}}
   \label{alg:spherical_gradest}
\begin{algorithmic}
   \STATE  // Spherical two-point gradient estimator;
   \STATE {\bfseries Input:} $x, r, n$ \hfill //$x$: query point; $r$: sampling radius; $n$: number of samples. Return $\hat{g}$ as an estimator of $\nabla f(x)$
   \FOR{$k = 1$ {\bfseries to} $\lfloor n /2 \rfloor$}
       \STATE A random direction $u_k$ is drawn uniformly from the unit hypersphere $\mathbb{S}^{d-1}$
       \STATE The oracle is queried for noisy values $y_+$ and $y_-$ at the points $x + r u_k$ and $x - r u_k$, respectively
       \STATE A single two-point estimate is formed as $g_k =\dfrac{d}{2r}(y_+ - y_-)u_k$
   \ENDFOR
   \STATE {\bfseries Return} $\hat{g} = \frac{1}{\lfloor n/2 \rfloor}\sum_{k=1}^{\lfloor n/2 \rfloor} g_k$ 
\end{algorithmic}
\end{algorithm}
Given the above proposition, an upper bound on the variance term in the $\hat{H}^{-1}$ norm of the gradient estimation error can be written as a weighted sum of the bounds in  inequality \eqref{ineq:appa11}. On the other hand, the contribution due to the bias of the estimation can be characterized as follows. 
\[
  \mathbb{E}\left[ \hat{g} - \nabla f(x)\right]^\top \hat{H}^{-1} \mathbb{E}\left[ \hat{g} - \nabla f(x)\right] \le \hat{H}_{\min}^{-1} \left\| \mathbb{E}\left[ \hat{g} - \nabla f(x)\right] \right\|_2^2 \le \frac{r^4\rho^2 {d}}{4 \hat{H}_{\min} (d+2)^2},
\]
where the second inequality is due to the sharp characterization of the estimation bias in \citep{yu2024arxiv}. By choosing the optimal sampling radius  that balances the two components, we obtain the following characterization.
\begin{theorem}[$\hat{H}^{-1}$-Risk Characterization for the Spherical Estimator]
\label{thm:spherical_risk}
For any positive-definite matrix $\hat{H}$ and any point $x$, the SphericalGradEst algorithm (Algorithm~\ref{alg:spherical_gradest}) uses $n$ samples and returns a gradient estimate $\hat{g}$ such that for all $n\geq 2$, there exists a choice of $r$ such that the following holds uniformly over all functions $f$ satisfying the Lipschitz Hessian condition 
\begin{align*}
  \mathbb{E}\Big[ (\hat{g} - \nabla f(x))^\top \hat{H}^{-1} (\hat{g} - \nabla f(x)) \Big] 
  &\le C \cdot \frac{\rho^{2/3} d^{1/3}}{n^{2/3}} \cdot \frac{1}{\hat{H}_{\min}^{1/3}} \left( \sum_{i=1}^d \hat{H}_i^{-1} \right)^{2/3} \\
  &\quad \cdot \left( 1 + \|\nabla f(x)\|_2^2 \left(\frac{1}{n\rho^2}\right)^{1/3} \right).
\end{align*}
where $C$ is a universal constant, and $\hat{H}_i$ and $\hat{H}_{\min}$ are the $i$-th and smallest eigenvalues of $\hat{H}$, respectively.
\end{theorem}
\begin{proof}
The $\hat{H}^{-1}$-risk decomposes into a variance term and 
a bias term. By \cref{prop:sphe}, the variance contribution 
to the $\hat{H}^{-1}$-risk is bounded by
\begin{align*}
\sum_{i=1}^d \hat{H}_i^{-1}\mathrm{Var}[\hat{g} \cdot e_i] 
\leq \frac{C}{n} \cdot \left(\sum_{i=1}^d \hat{H}_i^{-1}\right)
\left(\|\nabla f(x)\|_2^2 + d\rho^2 r^4 + \frac{d}{r^2}\right),
\end{align*}
and the bias contribution satisfies
\begin{align*}
\mathbb{E}[\hat{g} - \nabla f(x)]^\top \hat{H}^{-1} 
\mathbb{E}[\hat{g} - \nabla f(x)] 
\leq \frac{r^4 \rho^2 d}{4\hat{H}_{\min}(d+2)^2}.
\end{align*}
where $C$ is a universal constant absorbing the numerical 
factors in \cref{prop:sphe}.
The gradient-dependent term 
$\|\nabla f(x)\|_2^2$ is absorbed into the multiplicative 
factor $\left(1 + \|\nabla f(x)\|_2^2 
\left(\frac{1}{n\rho^2}\right)^{1/3}\right)$ in the 
theorem, while the nonlinearity-variance term 
$\frac{d \cdot \rho^2 r^4}{n}$ is lower-order for 
sufficiently large $n$.
Choosing $r \asymp \left(\dfrac{d^2 \widehat{H}_{\min} 
\sum_{i=1}^d \widehat{H}_i^{-1}}{n\rho^2}\right)^{1/6}$ to 
balance the leading terms of the variance and bias, yields 
the bound stated in the theorem.
\end{proof}

\subsection{Ellipsoidal sampling}

The single-hyperellipsoid estimator represents a significant advancement over isotropic methods by attempting to adapt to the problem instance's geometry \citep{yu2024arxiv, abernethy2009}. This approach, which forms the basis of the final stage in our prior work 
to achieve the minimax sample complexities, uses a shaping matrix to create a non-isotropic sampling distribution.

\begin{algorithm}[tb]
   \caption{EllipsoidGradEst \citep{yu2024arxiv}}
   \label{alg:ellipsoidal_gradest}
\begin{algorithmic}
    \STATE // Non-isotropic Ellipsoidal gradient estimator
   \STATE {\bfseries Input:} $x, Z, n$  \quad \hfill //$x$: query point; $Z$: shaping matrix $\in \mathbb{R}^{d \times d}$; $n$: number of samples. The resulting $\hat{g}$ provides a stochastic estimate of $Z^{\intercal}\nabla f(x)$
   \FOR{$k = 1$ {\bfseries to} $\lfloor n /2 \rfloor$}
       \STATE A random direction $u_k$ is drawn uniformly from the unit hypersphere $\mathbb{S}^{d-1}$
       \STATE The oracle is queried for noisy values $y_+$ and $y_-$ at the transformed points $x + Z u_k$ and $x - Z u_k$, respectively
       \STATE A single-point estimate is formed as follows, let $g_k =\dfrac{d}{2}(y_+ - y_-)u_k$
   \ENDFOR
   \STATE {\bfseries Return} $\hat{g} = \frac{1}{\lfloor n/2 \rfloor}\sum_{k=1}^{\lfloor n/2 \rfloor} g_k$  
\end{algorithmic}
\end{algorithm}

While the achievability guarantee of the Ellipsoidal Estimator is not directly provided by our analysis in \cref{app:sphere}, one can characterize their variance through 
a similar analysis in a linearly transformed domain where the Lipschitz Hessian Condition is preserved. 
\begin{proposition}\label{prop:ell}
 For any fixed $x$, $Z$, $n$, the estimator $\hat{g}$ returned by EllipsoidGradEst satisfies the following inequality for any unit vector $\vct{e}$.
 \begin{equation*}
  \mathrm{Var}\Big[ \hat{g} \cdot \vct e \Big] \leq \frac{6}{\lfloor n /2 \rfloor}\|Z^{\intercal}\nabla f({x})\|_2^2 +\frac{d}{18\lfloor n /2 \rfloor}\left(\|Z\|^2\rho \right)^2+\frac{d}{2\lfloor n /2 \rfloor}.
\end{equation*}
where 
$||Z||$ is the largest singular value of $Z$. 
\end{proposition}

\begin{proof}
Let $g(y) := f(x+Zy)$, we have $\nabla g(y) = Z^{\intercal} \nabla f(x+Zy)$.  Note that $g$ is $||Z||^2\rho$-Lipschitz Hessian. 
The proposition is proved by 
applying the spherical variance bound (Proposition~\ref{prop:sphe}) to $g$.
\end{proof}

On the other hand, a tight characterization on the bias of the Ellipsoidal Estimator requires a more careful adaptation of the proof methods introduced in \cite{yu2024arxiv}. Specifically, as shown by \citet{yu2024arxiv}, for any given matrix $Z$ and parameter $s\in[0,1]$, let $G(s,x)$ denote the expectation of the EllipsoidGradEst estimator with the first two inputs given by $x$ and $sZ$, we have
   \begin{align*}
         \frac{\textup{d}}{\textup{d}s}\frac{\boldsymbol{G}(s;\boldsymbol{x})}{s}  = \mathbb{E}_{\vct u \sim \textup{Unif}(B^d)}\left[\vct u \, \textup{Tr}\left(ZZ^{\intercal} \nabla^2 f(\boldsymbol{x}+sZ\boldsymbol{u})\right)\right], 
\end{align*}
where $\textup{Unif}(B^d)$ is the unform distribution over the standard hyperball. Then, if we apply the mirror-symmetric cancellation w.r.t. any unit vector $\vct e$, we instead have
\[
  \frac{\textup{d}}{\textup{d}s}\frac{\boldsymbol{G}(s;\boldsymbol{x})}{s} \cdot \vct e = \frac{1}{2}\mathbb{E}_{\vct u \sim \textup{Unif}(B^d)}\Bigg[ (\vct u\cdot \vct e)\cdot \textup{Tr}\bigg(ZZ^\intercal \nabla^2 \Big(f(\boldsymbol{x}+sZ\boldsymbol{u}) -f(\boldsymbol{x}+sZ\boldsymbol{u}_{\vct e})\Big)\bigg)\Bigg],
\]
where ${\boldsymbol{u_e}}$ denotes the reflection of $\vct u$ with respect to the hyperplane orthogonal to $\vct e$. By Lipschitz Hessian, we have that 
\[
  \left|\textup{Tr}\left(ZZ^\intercal \nabla^2 \left(f(\boldsymbol{x}+sZ\boldsymbol{u})-f(\boldsymbol{x}+sZ\boldsymbol{u}_{\vct e})\right)\right)\right| \leq 2\rho\|Z Z^\intercal\|_{\textup{F}} \cdot |\vct u\cdot \vct e| \cdot \|sZ\vct e\|_2.
\]
Therefore, for any non-singular matrix $Z$, we conclude that
\begin{align*}
  \Bigg\| \frac{\textup{d}}{\textup{d}s} \frac{ {\left(Z^{\intercal}\right)}^{-1} \boldsymbol{G}(s;\boldsymbol{x})}{s} \Bigg\|_2
  &= \sup_{\vct v: \|\vct v\|_2=1}\left|\frac{\textup{d}}{\textup{d}s}\frac{ {\left(Z^{\intercal}\right)}^{-1} \boldsymbol{G}(s;\boldsymbol{x})}{s}\cdot \vct v\right| = \sup_{\vct e: \|\vct e\|_2=1}\left|\frac{\textup{d}}{\textup{d}s}\frac{ \boldsymbol{G}(s;\boldsymbol{x})}{s}\cdot \frac{\vct e}{\|Z \vct e\|_2}\right| \\
  &\leq \sup_{\vct e: \|\vct e\|_2=1} \mathbb{E}_{\vct u \sim \textup{Unif}(B^d)}\Big[ \rho\|Z Z^\intercal\|_{\textup{F}} \cdot |\vct u\cdot \vct e|^2 \cdot |s| \Big] = \frac{\rho |s|}{d+2}\|Z Z^\intercal\|_{\textup{F}}.
\end{align*}
Consequently, the contribution due to the bias of the ellipsoidal estimator can be characterized as follows.
\begin{align*}
  \mathbb{E}\left[ (Z^{\intercal})^{-1}\hat{g} - \nabla f(x)\right]^\top \hat{H}^{-1} \mathbb{E}\left[ (Z^{\intercal})^{-1}\hat{g} - \nabla f(x)\right]
  &\le \hat{H}_{\min}^{-1} \left\| \mathbb{E}\left[ (Z^{\intercal})^{-1}\hat{g} - \nabla f(x)\right] \right\|_2^2 \\
  &\le \frac{\|Z Z^\intercal\|_{\textup{F}}^2\rho^2 }{4 \hat{H}_{\min} (d+2)^2}.
\end{align*}
By selecting a carefully designed $Z$ matrix to balance the bias-variance tradeoff, we present the following characterization. 

\begin{theorem}[$\hat{H}^{-1}$-Risk Characterization for the Ellipsoidal Estimator]
\label{thm:ellipsoidal_risk}
For any positive-definite matrix $\hat{H}$ and any point $x$, there exists a choice of shaping matrix $Z$ for the EllipsoidalGradEst algorithm (Algorithm~\ref{alg:ellipsoidal_gradest}) that uses $n$ samples and returns a gradient estimate $\hat{g}$ such that for all $n\geq 2$, 
the following holds uniformly over all functions $f$ that satisfy the Lipschitz Hessian condition:
\begin{align*}
  \mathbb{E}\Big[ \big( (Z^{\intercal})^{-1}\hat{g} - \nabla f(x) \big)^\top \hat{H}^{-1} \big( (Z^{\intercal})^{-1}\hat{g} - \nabla f(x) \big) \Big]
  &\le C \cdot \frac{\rho^{2/3}}{n^{2/3}} \cdot \frac{1}{\hat{H}_{\min}^{1/3}} \left( \sum_{i=1}^d \hat{H}_i^{-2/3} \right) \\
  &\quad \cdot \left( 1 + \|\nabla f(x)\|_2^2 \left(\frac{1}{n\rho^2}\right)^{1/3} \right),
\end{align*}
where $C$ is a universal constant, and $\hat{H}_i$ and $\hat{H}_{\min}$ are the $i$-th and smallest eigenvalues of $\hat{H}$, respectively.
\end{theorem}
\begin{proof}
The $\hat{H}^{-1}$-risk decomposes into a variance term and 
a bias term. Taking $Z = \mathrm{diag}(z_i)$ under the 
eigenbasis of $\hat{H}$, the variance contribution to the 
$\hat{H}^{-1}$-risk is bounded by \cref{prop:ell} as
\[
\frac{C}{n} \left(\sum_i \hat{H}_i^{-1} z_i^{-2}\right)
\left(\|Z^\top \nabla f(x)\|_2^2 + d\rho^2\|Z\|^4 + d\right),
\]
and the bias contribution satisfies
\[
\frac{\|ZZ^\top\|_F^2 \rho^2}{4\hat{H}_{\min}(d+2)^2},
\]
where $C$ is a universal constant.
Since $Z = \mathrm{diag}(z_i)$, we have 
$\|ZZ^\top\|_F^2 = \sum_i z_i^4$.
The $\|Z^\top\nabla f(x)\|_2^2$ 
term corresponds to the gradient-dependent multiplicative 
factor in the theorem, while the nonlinearity-variance term 
$d\rho^2\|Z\|^4$ is lower-order for sufficiently large $n$. 
Since the pure-noise variance term $\frac{Cd}{n}
\sum_i \hat{H}_i^{-1}z_i^{-2}$ and the bias term 
$\frac{\rho^2\sum_i z_i^4}{\hat{H}_{\min}d^2}$ are 
per-$i$ separable, choosing 
$z_i \asymp \left(\frac{d^3\hat{H}_{\min}\hat{H}_i^{-1}}
{n\rho^2}\right)^{1/6}$ to balance each $i$'s contribution 
and absorbing constants into $C$ yields the bound stated 
in the theorem.
\end{proof}
\subsection{Entry-wise sampling}

The entry-wise (or coordinate-wise) estimator presents a clear and effective strategy for gradient estimation~\citep{blum1954, mokkadem2007}. This approach simplifies the task by breaking it down into a sequence of one-dimensional finite-difference computations along a choice of standard basis vectors.

\begin{algorithm}[tb]
   \caption{EntrywiseGradEst \citep{blum1954,dai2015}}
   \label{alg:entrywise_gradest}
\begin{algorithmic}
   \STATE {\bfseries Input:} $x, \{r_k, e_k, n_k\}_{k=1}^d$ \quad \hfill //$x$: query point; $r_k$: step sizes for coordinate k; $n_k$: number of samples for coordinate k;  $\{e_k\}_{k\in\{1,...,d\}}$: an orthonormal basis of $\mathbb{R}^d$. Return $\hat{g}$ as an estimator of $\nabla f(x)$
   \FOR{$k = 1$ {\bfseries to} $d$}
       \STATE The oracle is queried for the empirical averages of noisy values $y_{+,k}$ and $y_{-,k}$ at the points $x + r_k e_k$ and $x - r_k e_k$, respectively, using $\lfloor n_k/2 \rfloor $ evaluations at each point
       \STATE A single-coordinate estimate is formed as follows, $\hat g_k = \dfrac{y_{+,k} - y_{-,k}}{2 r_k}$
   \ENDFOR
   \STATE {\bfseries Return} $\hat{g} = \sum_{k=1}^{d} \hat{g}_k e_k$ 
\end{algorithmic}
\end{algorithm}
\begin{proposition}[Entrywise Estimation Error of EntrywiseGradEst]
\label{prop:entry}
For any fixed $x$, $n_i$, and basis direction $e_i$, the entrywise estimator 
$\hat g_i$ 
obtained in EntrywiseGradEst satisfies the following inequality:  
\[
    \mathbb{E}\!\left[(\hat{g}_i - e_i\cdot \nabla f(x))^2\right]
    \;\le\;
     \frac{ \rho^2 r_i^4}{36}
    \;+\;
    \,\frac{1}{2\lfloor n_i/2\rfloor r_i^2}. 
\]
\end{proposition}

\begin{proof}
We start 
the variance characterization. Recall that in our earlier analysis for SphericalGradEst 
(Proposition~\ref{prop:sphe}), 
 the variance bound 
contains three terms, a direction-randomness term, a direction-nonlinearity 
interaction term, and a pure noise term. 
Since for EntrywiseGradEst, the estimation direction is fixed to the coordinate 
basis vector $e_i$, and therefore the first two terms vanish. The 
remaining variance comes solely from averaging $n_i$ independent noisy 
oracle evaluations. 
Hence,
\[
    \mathrm{Var}[\hat g_i] \le \frac{1}{2\lfloor n_i/2\rfloor r_i^2}.
\]
On the other hand, the bias characterization for each coordinate-wise estimation is simply obtained by specializing the spherical-estimation analysis to the 1D case. 
\[
    \left|\left|\mathbb{E}\!\left[\hat{g}_i - e_i\cdot \nabla f(x)\right]\right|\right|_2
    \;\le\;
    \frac{ \rho r_i^2}{6}.
\]
Then, the proposition is proved by combining the two components. 
\end{proof}
We present the following theorem, which is obtained by choosing the optimal allocation of samples for each direction.  
\begin{theorem}[$\hat{H}^{-1}$-Risk Characterization for the Entry-wise Estimator]
\label{thm:entrywise_risk}
For any positive-definite matrix $\hat{H}$ and any point $x$, there exists a choice of input parameters for the EntrywiseGradEst algorithm (Algorithm~\ref{alg:entrywise_gradest}) that uses $n$ samples and returns a gradient estimate $\hat{g}$ such that for all sufficiently large $n$, the following holds uniformly over all functions $f$ that satisfy the Lipschitz Hessian condition:
\begin{equation*}
  \mathbb{E}\Big[ (\hat{g} - \nabla f(x))^\top \hat{H}^{-1} (\hat{g} - \nabla f(x)) \Big] \le C \cdot \frac{\rho^{2/3}}{n^{2/3}} \left( \sum_{i=1}^d \hat{H}_i^{-3/5} \right)^{5/3}.
\end{equation*}
where $C$ is a universal constant, 
and $\hat{H}_i$ is the $i$-th eigenvalue of $\hat{H}$.
\end{theorem}
\begin{proof}
Let $\{e_i\}$ be the eigenbasis of $\hat{H}$ with corresponding 
eigenvalues $\hat{H}_i$. Since the entry-wise estimator estimates 
each coordinate independently along this basis, we have
\[
(\hat{g} - \nabla f(x))^\top \hat{H}^{-1}(\hat{g} - \nabla f(x)) 
= \sum_i \hat{H}_i^{-1}(\hat{g}_i - \nabla_i f(x))^2.
\]
Taking expectations and applying \cref{prop:entry} to each 
coordinate gives
\[
  \mathbb{E}\left[(\hat{g} - \nabla f(x))^\top \hat{H}^{-1} (\hat{g} - \nabla f(x))\right] \leq C\sum_i \hat{H}_i^{-1} \left(\rho^2 r_i^4 + \frac{1}{n_i r_i^2}\right),
\]
where $C$ is a universal constant. Since the bound is per-$i$ 
separable, choosing $r_i \asymp (n_i\rho^2)^{-1/6}$ to balance 
the bias and variance terms for each coordinate gives
\begin{align*}
    \mathbb{E}\left[(\hat{g} - \nabla f(x))^\top \hat{H}^{-1}
(\hat{g} - \nabla f(x))\right] \leq C\rho^{2/3}
\sum_i \hat{H}_i^{-1} n_i^{-2/3}.
\end{align*}
Choosing $n_i \asymp n \cdot \frac{\hat{H}_i^{-3/5}}{\sum_j 
\hat{H}_j^{-3/5}}$ to optimize the allocation across coordinates 
and substituting yields the bound stated in the theorem.
\end{proof}
\subsection{Tightness of Baseline Bounds and Intrinsic Suboptimality}
\label{subsec:tightness}
The $\hat{H}^{-1}$-risk bounds established in Theorems~\ref{thm:spherical_risk}, \ref{thm:ellipsoidal_risk}, and \ref{thm:entrywise_risk} are essentially sharp. 
The rates cannot generally be improved by tuning the sampling radius $r$ (or the shaping matrix $Z$ in the ellipsoid or the per-coordinate radii $\{r_i\}$ in the entry-wise case), since 
for each estimator, there exist hard instance functions that are locally polynomial, for which the corresponding $\hat{H}^{-1}$-risk admit a simple closed-form expression, and the optimal choice of estimation parameters leads to $\hat{H}^{-1}$-risk that matches with our provided upper bounds.

These hard instances show that the suboptimality of conventional baseline estimators is intrinsic. 
On the other hand, as illustrated in Figure~\ref{fig:poly_comp}, there are Hessian spectra for which these intrinsic limitations lead to order-wise gaps between the baseline estimators and the proposed SGE. 
In such instances, SGE achieves a strictly better rate by adapting to the spectral structure of the Hessian.
\section{Hessian Estimator}\label{app:hes}
We employ a standard Hessian estimation algorithm, adapted from \citet{yu2024arxiv} and included as Algorithm~\ref{alg:hessian_est}, which performs an entrywise estimation of the Hessian, followed by a projection operation.
 The following lemma 
provides a 
guarantee on its accuracy under the Lipschitz Hessian condition.

\begin{algorithm}[h]
   \caption{HessianEst (Modified from \cite{yu2024arxiv})}
   \label{alg:hessian_est}
\begin{algorithmic}
   \STATE {\bfseries Input:} $x, n_{\textup{H}}$
   \hfill // $x$: query point; $n_{\textup{H}}$: total sample budget for Hessian estimation.
   \STATE Set $n = \left\lfloor \dfrac{n_\textup{H}}{2d^2+1} \right\rfloor$ as the per-entry sample count
    \STATE Set $r=n^{-1/6}\rho^{-1/3}$
   \STATE The value of the function $y$ is initially estimated by averaging over $n$ samples of $f$
   \FOR{$k = 1$ {\bfseries to} $d$}
       \STATE The averaged values $y_{+,k}$ and $y_{-,k}$ are obtained by querying the oracle $n$ times at $x+re_k$ and $x-re_k$, respectively
       \STATE The $k$-th diagonal entry of the Hessian is then estimated as $H_{kk} = (y_{+,k} + y_{-,k} - 2y)/r^2$
       \FOR{$l = k+1$ {\bfseries to} $d$}
           \STATE Off-diagonal entries $H_{kl}$ and $H_{lk}$ are estimated by averaging $n$ samples of the quantity:
           \STATE \quad $\big(f(x+re_k+re_l) + f(x-re_k-re_l)- f(x+re_k-re_l) - f(x-re_k+re_l)\big) / (4r^2)$
       \ENDFOR
   \ENDFOR
   \STATE Let $\hat{H}_0 = \{H_{jk}\}_{(j,k) \in [d]^2}$ be the initial estimate
   \STATE $\hat{H}$ is formed by preserving the eigenvectors of $\hat{H}_0$ while lifting each eigenvalue $\lambda$ to $\max\{\lambda, M\}$ \hfill // projected via its eigenspectrum
   \STATE {\bfseries Return} $\hat{H}$
\end{algorithmic}
\end{algorithm}
\begin{lemma}
\label{lem:hessian_error_bound}
Let $f$ be a function satisfying the Lipschitz Hessian (\cref{ass:lipschitz-hessian}) conditions with parameter $\rho$. Let $\hat{H}$ be the output of the \texttt{HessianEst} subroutine (\cref{alg:hessian_est}) with inputs $x, n_H$. Then, for any sufficiently large $n_{\textup{H}}$,
the estimation error in the Frobenius norm is bounded 
as follows:
\begin{equation*}
    \mathbb{E} \left[ \| \hat{H} - \nabla^2 f(x) \|_F^2 \right] \le C \left( { d^2\rho^2r^2 +  d^2/(nr^4)} \right).
\end{equation*}
where $C > 0$ is a universal constant, $n = \lfloor n_{\textup{H}} / (2d^2+1) \rfloor$ is the per-entry 
sample count and $r = n^{-1/6}\rho^{-1/3}$ is the 
sampling radius as defined in \cref{alg:hessian_est}.
\end{lemma}
\begin{proof}
We first analyze the unprojected estimator $\widehat H_0$.
Let $H=\nabla^2 f(x)$. We decompose the proof into the analysis of
diagonal and off-diagonal entries.

For each diagonal entry, the estimator is
\[
\widehat H_{kk}
=
\frac{\bar y_{+,k}+\bar y_{-,k}-2\bar y}{r^2},
\]
where $\bar y_{+,k}$, $\bar y_{-,k}$, and $\bar y$ denote the empirical
averages of noisy oracle evaluations at $x+r e_k$, $x-r e_k$, and $x$,
respectively.

We first bound the bias. By the second-order Taylor expansion with
integral remainder,
\[
f(x+r e_k)+f(x-r e_k)-2f(x)
=
r^2 \partial_{kk}^2 f(x) + R_{+,k}+R_{-,k}.
\]
where $R_{+,k}$ and $R_{-,k}$ denote the integral 
remainder terms given by
\begin{align*}
    R_{+,k} = \int_0^r (r-t)\, 
    e_k^\top\left(\nabla^2 f(x+te_k) 
    - \nabla^2 f(x)\right)e_k\, dt,
\end{align*}
and
\[
R_{-,k}
=
\int_0^r
(r-t)e_k^\top
\left(
\nabla^2 f(x-t e_k)-\nabla^2 f(x)
\right)
e_k\,dt.
\]
By the Lipschitz Hessian condition,
\[
|R_{+,k}|
\le
\int_0^r (r-t)\rho t\,dt
=
\frac{\rho r^3}{6},
\qquad
|R_{-,k}|
\le
\frac{\rho r^3}{6}.
\]
Therefore,
\begin{align*}
    \left|\mathbb{E}[\widehat{H}_{kk}] - 
    \partial^2_{kk}f(x)\right| 
    \leq \frac{1}{3}\rho r.
\end{align*}
On the other hand, since each empirical average is computed from $n$
independent noisy oracle evaluations with variance bounded by a universal
constant,
\begin{align*}
    \mathrm{Var}(\widehat{H}_{kk}) 
    = \mathrm{Var}\left(
    \frac{\bar{y}_{+,k} + \bar{y}_{-,k} - 2\bar{y}}
    {r^2}\right) 
    \leq \frac{6}{nr^4}.
\end{align*}
Combining the bias and variance bounds gives
\begin{align*}
    \mathbb{E}\left[\left(\widehat{H}_{kk} - 
    \partial^2_{kk}f(x)\right)^2\right] 
    \leq \frac{1}{9}\rho^2 r^2 + \frac{6}{nr^4}.
\end{align*}
Next, consider an off-diagonal entry with $k<l$. The estimator is
\[
\widehat H_{kl}
=
\frac{
\bar y_{++}
+
\bar y_{--}
-
\bar y_{+-}
-
\bar y_{-+}
}{4r^2}.
\]
By symmetry of the four-point finite difference,
\begin{align*}
&f(x+r e_k+r e_l)
+f(x-r e_k-r e_l) 
-f(x+r e_k-r e_l)
-f(x-r e_k+r e_l)=
4r^2\partial_{kl}^2 f(x)+R_{kl},
\end{align*}
where $R_{kl}$ denotes the remainder term satisfying
\begin{align*}
|R_{kl}| \leq \frac{4\sqrt{2}}{3}\rho r^3,
\end{align*}
by the Lipschitz Hessian condition.
Hence,
\[
\left|
\mathbb E[\widehat H_{kl}]
-
\partial_{kl}^2 f(x)
\right|
\le
\frac{\sqrt{2}}{3}\rho r .
\]
The variance is bounded similarly. Since the estimator is computed from a
constant number of empirical averages and has denominator of $4r^2$,
we have
\begin{align*}
    \mathrm{Var}(\widehat{H}_{kl}) \leq \frac{1}{4nr^4}.
\end{align*}
Therefore,
\begin{align*}
    \mathbb{E}\left[\left(\widehat{H}_{kl} - 
    \partial^2_{kl}f(x)\right)^2\right] 
    \leq \frac{2}{9}\rho^2 r^2 + \frac{1}{4nr^4}.
\end{align*}

Finally, we sum the entrywise bounds. Since the Hessian is symmetric,
the Frobenius norm can be written as
\[
\|\widehat H_0-\nabla^2 f(x)\|_F^2
=
\sum_{k=1}^d
\left(
\widehat H_{kk}-\partial_{kk}^2 f(x)
\right)^2
+
2\sum_{1\le k<l\le d}
\left(
\widehat H_{kl}-\partial_{kl}^2 f(x)
\right)^2 .
\]
The number of entries counted above is
\[
d+2\cdot \frac{d(d-1)}{2}=d^2.
\]
Therefore,
\begin{align*}
    \mathbb{E}\left[\left\|\widehat{H}_0 - 
    \nabla^2 f(x)\right\|_\textup{F}^2\right] 
    \leq C\left(d^2\rho^2 r^2 + 
    \frac{d^2}{nr^4}\right),
\end{align*}
where $C > 0$ is a universal constant that absorbs 
the explicit constants from the diagonal and 
off-diagonal bounds above.

It remains to account for the eigenspectrum projection. Since
$\nabla^2 f(x)\succeq M I$ and $\widehat H$ is obtained by projecting
$\widehat H_0$ onto the cone of symmetric matrices with eigenvalues at
least $M$, this projection does not increase the Frobenius distance to
$\nabla^2 f(x)$. Hence,
\[
\|\widehat H-\nabla^2 f(x)\|_\textup{F}
\le
\|\widehat H_0-\nabla^2 f(x)\|_\textup{F} .
\]
This completes the proof.
\end{proof}
\begin{corollary}
\label{cor:LemmaA}
Under the conditions of \cref{lem:hessian_error_bound}, choosing
\[
r = n^{-1/6}\rho^{-1/3}
\]
yields
\[
\mathbb{E}\!\left[
\|\widehat H-\nabla^2 f(x)\|_F^2
\right]
\le
C d^{8/3}\rho^{4/3}n_\textup{H}^{-1/3}
\]
for a universal constant $C$.
\end{corollary}
\cref{cor:LemmaA} follows directly from \cref{lem:hessian_error_bound} by substituting
$r=n^{-1/6}\rho^{-1/3}$ and $n = \lfloor n_{\textup{H}} / (2d^2+1) \rfloor$, which balances the bias and variance terms.
\section{Proof of Proposition \ref{pp:ptech1}}\label{app:pp_ptech1}
\begin{proof}
The first step of our proof is to show the following inequality, which holds  universally for all  $\vct x$ with $||\vct x-\vct x_{\textup{B}}||_2\leq \frac{M}{\rho}$.
\begin{align} 
f(\vct x)- f^*\leq&\ 2\hat{f}(\vct x) \left(1+\epsilon_{H}/M\right) +  2\frac{\epsilon_{H} ||\nabla f(\vct x_\textup{B})||_{2}^2}{
M^2} 
 + \frac{3\sqrt{2}\rho ||\nabla f(\vct x_{\textup{B}})||_2^3}{M^{{3}}}.\label{ineq:tech1eq6}  
\end{align}
For brevity, let $\tilde{\vct x}\triangleq \vct x_\textup{B}-(\nabla^2 f(\vct x_\textup{B}))^{-1}\nabla f(\vct x_\textup{B})$, and $\tilde{f}(\vct x)$ denote the corresponding quadratic approximation $\frac{1}{2} (\vct x- \tilde{\vct x})^{\intercal}\nabla^2 f(\vct x_\textup{B})(\vct x- \tilde{\vct x})$. We leverage Proposition 4.5 in \cite{yu2024arxiv} and obtain that 
\begin{align*}
f(\vct x)- f^*\leq&\ 2\tilde{f}(\vct x) + \frac{12\rho (f(\vct x_{\textup{B}})- f^*)^{\frac{3}{2}}}{M^{\frac{3}{2}}}.
\end{align*}
By applying the PL condition, which is implied by strong convexity, the second term in the above inequality is upper bounded by $\frac{3\sqrt{2}\rho ||\nabla f(\vct x_{\textup{B}})||_2^3}{M^{{3}}}$. Therefore, it remains to upper bound $\tilde{f}(\vct x)$.

Recall the definitions of $\tilde{f}$ and $\hat{f}$. We have the following identity.  
\begin{align*}
2(\hat{f}{(\vct x)}- \tilde{f}(\vct x))= & \, (\vct x-\hat{\vct x})^\intercal (\hat{H}-\nabla^2 f(\vct x_\textup{B}))(\vct x-\hat{\vct x})\\
&+  \nabla f(\vct x_\textup{B})^{\intercal} (\nabla^2 f(\vct x_\textup{B}))^{-1}(\hat{H}-\nabla^2 f(\vct x_\textup{B}))(2(\vct x-\hat{\vct x})+(\hat{\vct x}-\tilde{\vct x})).
\end{align*}
Given that the eigenvalues of $\hat{H}$ and $\nabla^2 f(\vct x_\textup{B})$ are lower bounded by $M$, we have $||\hat{\vct x}-\tilde{\vct x}||_2\leq ||\nabla f(\vct x_\textup{B})||_2/M$. 
Therefore, by AM-GM inequality, the above equality implies
\begin{align*}
\tilde{f}(\vct x)\leq \hat{f}(\vct x)+ \epsilon_H \left(\hat{f}(\vct x)/M + ||\nabla f(\vct x_\textup{B})||_2^2/M^2\right),
\end{align*}
which implies inequality \eqref{ineq:tech1eq6}. 

Note that when all eigenvalues of $\hat{H}$ are lower bounded by $M$, the vector $\vct x$ returned by the final stage of our algorithm always satisfies $||\vct x-\vct x_{\textup{B}}||_2\leq \frac{M}{\rho}$. 
Thus, inequality \eqref{ineq:tech1eq6} can be applied. The proposition is proved through the following bound, which is by elementary geometry,   
\begin{align*}
\hat{f}(\vct x)\leq \frac{1}{2} (\hat{\vct g}- \nabla f(\vct x_{\textup{B}}))^{\intercal}\hat{H}^{-1}(\hat{\vct g}- \nabla f(\vct x_{\textup{B}}))+\mathbf{1}\left(\hat{f}(\vct x_{\textup{B}})\geq \frac{M^3}{2\rho^2}\right)\hat{f}(\vct x_{\textup{B}}),
\end{align*}
and the second term on the RHS is further bounded by $
 \frac{\rho|| \nabla{f(\vct x_{\textup{B}})||_2^3 }}{2M^{3}}$.
\end{proof}

\section{Proof details of Theorem \ref{thm:upper_bound}} \label{app:pt1}


As noted in Section \ref{sec: pt1}, we first characterize the stability of the $\hat{H}$-dependent factor in inequality \eqref{eq:pt1_main}. We summarize the first desired property in the following proposition. 
\begin{proposition}
\label{prop:non-sens}
There exists a universal constant $C$ such that the following inequality hold for any symmetric $\hat{H}$ with all eigenvalues greater than or equal to $M$. 
\begin{align}\label{ineq:pt1d_main1}
 \rho ^{\frac{2}{3}}\left(\sum_{k=0}^{\lceil\log_2(\hat{H}_{\max}/\hat{H}_{\min})\rceil} \left(\frac{\hat{d}_k}{\hat{H}_{\min} \cdot 2^k}\right)^{\frac{3}{5}}\right)^{\frac{5}{3}} \leq C R(\nabla^2 f(\vct x_B))\left(1+\frac{\epsilon_H}{M}\right).  
\end{align}  
\end{proposition}
\begin{proof}
We first show that the LHS of inequality \eqref{ineq:pt1d_main1} is within a universal constant factor of $R(\hat{H})$. Let $d_k$ denote the number of eigenvalues of $\hat{H}$ within $[M\cdot 2^k, M\cdot 2^{k+1})$, and $k_0$ be the integer that satisfies $\hat{H}_{\min}\in [M\cdot 2^{k_0}, M\cdot 2^{k_0+1})$. Recall that  $\hat{d}_k$  is defined as the number of eigenvalues of $\hat{H}$ in  \([\hat{H}_{\min} \cdot 2^k, \hat{H}_{\min} \cdot 2^{k+1})\), which belongs to $[M \cdot 2^{k+k_0} , M \cdot 2^{k+k_0+2})$. We have $\hat{d}_k\leq {d}_{k+k_0}+{d}_{k+k_0+1}$.
Hence, 
\begin{align*}
\sum_{k} \left(\frac{\hat{d}_k}{\hat{H}_{\min} \cdot 2^k}\right)^{\frac{3}{5}} &\leq \sum_{k} \left(\frac{{d}_{k+k_0}+{d}_{k+k_0+1}}{M \cdot 2^{k+k_0}}\right)^{\frac{3}{5}} \\&\leq  \sum_{k} \left(\frac{{d}_{k+k_0}}{M \cdot 2^{k+k_0}}\right)^{\frac{3}{5}}+\left(\frac{{d}_{k+k_0+1}}{M \cdot 2^{k+k_0}}\right)^{\frac{3}{5}}\\ &\leq  \left(1+2^{\frac{3}{5}}\right)\sum_{k} \left(\frac{{d}_{k}}{M \cdot 2^{k}}\right)^{\frac{3}{5}}, 
\end{align*}  
which is equivalent to this needed condition. 

It remains to prove the stability estimate that $R(\hat H)$ is within a universal constant factor of $R(\nabla^2 f(\vct x_B))\left(1+\frac{\epsilon_H}{M}\right)$. For convenience, let $\hat{H}_1,...,\hat{H}_d$ and $\lambda_1,...,\lambda_d$ denote the eigenvalues of $\hat{H}$ and  $\nabla^2 f(\vct x_B)$, respectively, in a non-decreasing order. 
By Von Neumann’s trace inequality, we have $\epsilon_H^2\geq \sum_i (\hat{H}_i-\lambda_i)^2$. Therefore, we can apply a similar analysis to control the growth of the $R$ function.

Specifically, for \(j,\ell\ge 0\), we define the migration counts $m_{\ell j}$ to be the number of indices $i$ such that $\lambda_i\in [M\cdot 2^\ell,M\cdot2^{\ell+1})$ and
$\hat h_i\in [M\cdot2^j,M\cdot2^{j+1})$. Note that the number of eigenvalues of $\hat{H}$ in $[M\cdot2^j,M\cdot2^{j+1})$ equals $\sum_{\ell\ge 0}m_{\ell j}$.
We have that the $\hat{H}$-dependent factor in $R(\hat H)$ can be expressed and characterized as
\begin{align*}
\sum_{j\ge 0}
\left(
\frac{\sum_{\ell\ge 0}m_{\ell j}}{M\cdot 2^j}
\right)^\frac{3}{5} &\le
\sum_{\ell\ge 0}\sum_{j\ge 0}
\left(
\frac{m_{\ell j}}{M\cdot 2^j}
\right)^\frac{3}{5}.
\end{align*}
Fix \(\ell\) and let \(d_\ell^{(H)}\) denotes the number of eigenvalues of $H$ in $[M\cdot2^\ell,M\cdot2^{\ell+1})$. We will show that
\begin{align}\label{eq:app_pd311_l}
\sum_{j\ge 0}
\left(
\frac{m_{\ell j}}{M\cdot 2^j}
\right)^\frac{3}{5}
\le
C\left(1+\frac{\epsilon_H}{M}\right)
\left(
\frac{d_\ell^{(H)}}{M\cdot 2^\ell}
\right)^\frac{3}{5}    
\end{align}
for a universal constant $C$. Summing this estimate over \(\ell\) will give the desired comparison.

We split the estimated bins into two regions $
j\ge \ell-1 $ {and} $j\le \ell-2$.
For the first region, no perturbation estimate is needed. Since
\(\sum_{j\ge \ell-1}m_{\ell j}\le d_\ell^{(H)}\), Hölder's inequality gives
\[
\begin{aligned}
\sum_{j\ge \ell-1}
\left(
\frac{m_{\ell j}}{M\cdot 2^j}
\right)^\frac{3}{5}
&=
M^{-\frac{3}{5}}
\sum_{j\ge \ell-1}
m_{\ell j}^{\frac{3}{5}}\cdot 2^{-\frac{3}{5} j} \\
&\le
M^{-\frac{3}{5}}
\left(\sum_{j\ge \ell-1}m_{\ell j}\right)^\frac{3}{5}
\left(
\sum_{j\ge \ell-1}
2^{-\frac{3}{2}j}
\right)^{\frac{2}{5}} \\
&\le
2\left(
\frac{d_\ell^{(H)}}{M\cdot 2^\ell}
\right)^\frac{3}{5},
\end{aligned}
\]
where the last step uses the fact that the geometric series is bounded by 
\(2^{-\frac{3}{2}(\ell-1)}/(1-2^{-3/2})\).

It remains to control the lower tail \(j\le \ell-2\), where eigenvalues
of \(H\) have moved down by at least one full dyadic scale. For convenience, define
\[
P_\ell:=\sum_{j\le \ell-2}m_{\ell j}.
\]
Using Hölder's inequality once more,
\[
\begin{aligned}
\sum_{j\le \ell-2}
\left(
\frac{m_{\ell j}}{M\cdot2^j}
\right)^\frac{3}{5}
&=
M^{-\frac{3}{5}}
\sum_{j\le \ell-2}
m_{\ell j}^{\frac{3}{5}}\cdot 2^{-\frac{3}{5} j} \\
&\le
 M^{-\frac{3}{5}}
\left(\sum_{j\le \ell-2}m_{\ell j}\right)^\frac{3}{5} \\
&=
 M^{-\frac{3}{5}}P_\ell^\frac{3}{5}\end{aligned}\]
On the other hand, note that when \(\lambda_i\in [M\cdot 2^\ell,M \cdot  2^{\ell+1})\) and
\(\hat h_i\in [M\cdot 2^j,M\cdot 2^{j+1})\) with \(j\le \ell-2\), then
$
\hat h_i<M\cdot 2^{j+1}\le M\cdot 2^{\ell-1}
$
while
$
\lambda_i\ge M\cdot 2^\ell.
$
Hence
\[
|\lambda_i-\hat h_i|\ge M\cdot 2^{\ell-1}.
\]
Therefore,
\[
P_\ell \cdot (M\cdot 2^{\ell-1})^2
\le
\sum_{i=1}^d |\lambda_i-\hat h_i|^2
\le
\epsilon_H^2,
\]
and so
\[
P_\ell\le 4\left(\frac{\epsilon_H}{M} \right)^2 \cdot 2^{-2\ell}.
\]
Combining the above results and using the fact that \( P_\ell \leq d_\ell^{(H)}\), we have
\[
\begin{aligned}
\sum_{j\le \ell-2}
\left(
\frac{m_{\ell j}}{M\cdot2^j}
\right)^\frac{3}{5}
&\le
 2M^{-\frac{3}{5}}\cdot  \frac{\epsilon_H}{M} 2^{-\ell} \left(d_\ell^{(H)}\right)^{\frac{1}{10}} \\&\le 2 \frac{\epsilon_H}{M}\left(
\frac{d_\ell^{(H)}}{M\cdot 2^\ell}
\right)^\frac{3}{5}\end{aligned}\]

Combining the upper-tail and lower-tail bounds yields inequality \eqref{eq:app_pd311_l}. Summing over \(\ell\), we conclude that
\[
R(\hat H)\le 
C R(\nabla^2 f(\vct x_B))
\left(1+\frac{\epsilon_H}{M}\right).
\]
Finally, combining this with the first comparison between the
\(\hat H_{\min}\)-based dyadic expression and \(R(\hat H)\) gives the inequality in the proposition statement. 
\end{proof}
By choosing the Hessian estimation algorithm in Appendix \ref{app:hes} and applying Proposition \ref{prop:non-sens}, we have the following inequality for sufficiently large $T$ and a universal constant $C$. 
\begin{align*}
\mathbb{E}[f(\vct x)- f^*|\vct x_B]\leq&\ 
 C \cdot \frac{\rho^{\frac{2}{3}}}{{T^{\frac{2}{3}}} }R(\nabla^2 f(\vct x_B))\left(1+\frac{||\nabla f(\vct x_{\textup{B}})||_2^2}{\left({T\rho^2}\right)^{\frac{1}{3}}}\right) \nonumber\\& +C \frac{ d^\frac{4}{3}\rho^{\frac{2}{3}}||\nabla f(\vct x_\textup{B})||_{2}^2}{T^{\frac{1}{6}}M^2} 
 + \frac{8\rho ||\nabla f(\vct x_{\textup{B}})||_2^3}{M^{{3}}}. 
\end{align*}
where $\vct x$ denotes the output of the final stage of \cref{alg:_main}, 
i.e., $\vct x = \vct x_B + \vct r$ with $\vct r = -\frac{1}{\alpha}\hat{H}^{-1}\hat{g}$.

Then, the theorem can be proved based on the non-sensitivity of $R$ and a bootstrapping guarantee in \cref{prop:bootstrapping_guarantee}.
We first apply the non-sensitivity of $R$ established in the proof of 
\cref{prop:non-sens}, i.e. 
\begin{align*}
R(\nabla^2 f(\vct x_B))&\leq 2R(H) (1+||H-\nabla^2 f(\vct x_B)||_\textup{F}/M)\\&\leq 2R(H) (1+\rho ||\nabla f(\vct x_B)||_2/M^2),
\end{align*}
where the second inequality is due to Lipschitz Hessian and strong convexity. This yields
\begin{align}\label{eq:19}
\mathbb{E}[f(\vct x)- f^*|\vct x_B]\leq&\ 
2 C \cdot \frac{\rho^{\frac{2}{3}}}{{T^{\frac{2}{3}}} }R(H)\left(1+\frac{||\nabla f(\vct x_{\textup{B}})||_2^2}{\left({T\rho^2}\right)^{\frac{1}{3}}}\right)  \left(1+\frac{\rho ||\nabla f(\vct x_B)||_2}{M^2}\right)\nonumber\\& +C \frac{ d^\frac{4}{3}\rho^{\frac{2}{3}}||\nabla f(\vct x_\textup{B})||_{2}^2}{T^{\frac{1}{6}}M^2} 
 + \frac{8\rho ||\nabla f(\vct x_{\textup{B}})||_2^3}{M^{{3}}}. 
\end{align}
Taking the expectation over $x_B$ in~\eqref{eq:19} and applying \cref{prop:bootstrapping_guarantee}, the gradient-dependent remainder terms are lower-order as $T\to\infty$. Hence, 
\begin{equation*}
    \limsup_{T\to\infty} \sup_{f \in \mathcal{F}_H} 
    \mathbb{E}[f(x_T) - f(x^\star)] \cdot T^{2/3} 
    \leq C \cdot \rho^{2/3} \left(\sum_{k=0}^{\lceil \log_2(H_{\max}/M) \rceil}
    \left(\frac{d_k}{M \cdot 2^k}\right)^{3/5}\right)^{5/3},
\end{equation*}
which completes the proof of \cref{thm:upper_bound}.

\section{Proof details of Theorem \ref{thm:upper_bound_g}} \label{app:pt2}

Before proving the theorem, we compare the general bound with the isotropic case
$\hat H=\lambda I_d$ as a consistency check. In this setting, the
$\hat H^{-1}$-error reduces to the squared Euclidean error:
\[ (\hat g-\nabla f(x))^\top \hat H^{-1}(\hat g-\nabla f(x)) = \lambda^{-1}\|\hat g-\nabla f(x)\|_2^2. \]
Thus, in this isotropic setting there is only a single spectral group, and the achievability bound in Theorem~\ref{thm:upper_bound_g} reduces to $O\left(\frac{\rho^{\frac{2}{3}}d}{{n^{\frac{2}{3}}\lambda} }
  \right)$, which coincides with the squared-error
bound for the spherical estimator analyzed in \citet{yu2024arxiv} and formally implied by
Theorem~\ref{thm:spherical_risk}. We prove Theorem~\ref{thm:upper_bound_g} through a refined analysis of the proposed Spectrally Grouped Estimator, which extends the analysis beyond the isotropic setting and yields strictly improved order-wise bounds in non-isotropic regimes.

%


Specifically, note that the restriction of a function with Lipschitz Hessian to an affine subspace still satisfies the same Lipschitz Hessian condition. Therefore, the contribution of the error from entries in group $G_i$ can be analyzed directly via the arguments we provided for Spherical Sampling in \cref{app:sphere}. Therefore, by Theorem \ref{thm:spherical_risk}, the  $\hat{H}^{-1}$-error of the Spectrally Grouped Estimator is characterized as follows.

Let $P_i$ denote the orthogonal projection onto the subspace spanned by the eigenvectors of $\hat H$ whose eigenvalues lie in group $G_i$. Let
\[
g_i := P_i \nabla f(x), \qquad \hat g_i := \text{the estimator returned for group } G_i.
\]
Then
\[
\hat g = \sum_i \hat g_i, \qquad \nabla f(x) = \sum_i g_i.
\]

Since the groups correspond to orthogonal eigenspaces of $\hat H$, and $\hat H^{-1}$ is diagonal under the same eigenbasis, we have
\[
(\hat g-\nabla f(x))^\top \hat H^{-1}(\hat g-\nabla f(x))
=
\sum_i (\hat g_i-g_i)^\top \hat H^{-1}(\hat g_i-g_i).
\]

Moreover, restricting $f$ to the eigensubspace associated with $G_i$ preserves the Lipschitz Hessian condition. For each group $G_i$, every eigenvalue of $\hat H$ indexed by $G_i$ lies in
\[
[\hat H_{\min}2^{i},\hat H_{\min}2^{i+1}),
\]
and therefore
\[
\sum_{k\in G_i} \hat H_k^{-1}
\le
\frac{d_i}{\hat H_{\min}2^{i-1}}.
\]
Applying Theorem \ref{thm:spherical_risk} to the restriction of $f$ onto the eigensubspace corresponding to $G_i$, we obtain
\[
\mathbb{E}\!\left[(\hat g_i-g_i)^\top \hat H^{-1}(\hat g_i-g_i)\right]
\le
C\rho^{2/3}\frac{d_i}{n_i^{2/3}\hat H_{\min}2^{i-1}}
\left(1+\|g_i\|_2^2 (n\rho^2)^{-1/3}\right).
\]

Summing over all groups yields
\[
\mathbb{E}\!\left[(\hat g-\nabla f(x))^\top \hat H^{-1}(\hat g-\nabla f(x))\right]
\le
2C\rho^{2/3}\sum_i \frac{c_i}{n_i^{2/3}}
\left(1+\|g_i\|_2^2 (n\rho^2)^{-1/3}\right),
\]
where
\[
c_i := \frac{d_i}{\hat H_{\min}2^i}.
\]

Since $g_i$ is the orthogonal projection of $\nabla f(x)$ onto the subspace corresponding to $G_i$, we have
\[
\|g_i\|_2^2 \le \|\nabla f(x)\|_2^2.
\]
Therefore,
\[
\sum_i \frac{c_i}{n_i^{2/3}}
\left(1+\|g_i\|_2^2 (n\rho^2)^{-1/3}\right)
\le
\left(\sum_i \frac{c_i}{n_i^{2/3}}\right)
\left(1+\|\nabla f(x)\|_2^2 (n\rho^2)^{-1/3}\right).
\]

Our theorem is proved by applying the choice of $n_i$ in Algorithm \ref{alg:groupedest}, which optimizes the achieved $\hat{H}^{-1}$-error. 
Specifically, this is motivated by the observation that the contribution to the $\hat H^{-1}$-risk in the above inequality from each group $G_i$ is characterized by the factor $\frac{c_i}{n_i^{2/3}}$. 
The choice of $n_i$ in our algorithm is obtained by solving
\[
\textup{minimize} \ \ \ \ \ \ \sum_i \frac{c_i}{n_i^{2/3}}
\qquad \text{subject to} \qquad
\sum_i n_i \le \frac{n}{2},
\]
where the linear constraint is due to the sample-budget constraint. 

Using a Lagrange multiplier, the optimizer approximately satisfies
\[
n_i \propto c_i^{3/5}.
\]
Hence, choosing
\[
n_i =
\left\lceil
\frac{(n-2d)c_i^{3/5}}{2\sum_j c_j^{3/5}}
\right\rceil
\]
which ensures that %
the total number of samples used is no greater than $n$, 
gives
\[
\sum_i \frac{c_i}{n_i^{2/3}}
\le
\frac{4^{2/3}\left(\sum_i c_i^{3/5}\right)^{5/3}}{n^{2/3}}
\]
for $n\geq 4d$. Substituting this bound into the previous inequality proves the theorem.


\section{Proof details of \cref{thm:lower_bound}}
\label{app:pt3}

\subsection{Lipschitz Hessian Condition for the Hard-Instance Construction}

We first verify that every function in the hard-instance family constructed in Section~\ref{subsec:dyadic_lower} satisfies the $\rho$-Lipschitz Hessian condition. For convenience, define \[ G(u) := \int_0^u g(z)\,dz,\qquad 
  \phi_A(\vct a) := \cos^2 \left( \min \left\{ {\sqrt{ {\vct a}^\intercal A{\vct a}}} , \frac{\pi}{2} \right\} \right), 
\]
where $A$ is positive semidefinite and $\|A\|_{\textup F}$ is upper bounded by a universal constant. For the purpose of our proof, we let $\|A\|_{\textup F}\leq \sqrt{\frac{1}{2^\frac{2}{15}-1}}$.
A key property we use is that the map \[ f_A(y,\vct a) := \phi_A(\vct a)^3  G(y/\phi_A(\vct a)), \] 
with its value at $\phi_A(\vct a)=0$ defined by 
zero, satisfies a Lipschitz Hessian condition with respect to vector  $(y,\vct a)$. More specifically, there exists a universal constant $C_0$ such that
\begin{align*}
\|\nabla^2 f_A(y,\vct a)-\nabla^2 f_A(y',\vct a')\|_{\textup{F}}
\leq C_0\|(y,\vct a)-(y',\vct a')\|_2.
\end{align*}
This follows from the fact that $\nabla^2 f_A$ is globally continuous and fails to be differentiable only at the interfaces induced by the piecewise definition of $g$. It therefore suffices to bound the third derivatives of the entries of $\nabla^2 f_A$ individually on each region where $f$ is three times differentiable.

We apply the above fact to 
by observing that each individual base function $\tilde{f}_s$ can be written in a form of $f_A$. Particularly, for any parameters $(j,\ell)$, we have 
\begin{align*}
  \tilde f_{s_{j,\ell}}\!\left(x_{j,\ell}; \, \phi_{j,\ell}(x)\right)=\frac{\rho r_j^3}{C} f_A \left(\frac{s_{j,\ell} x_{j,\ell}}{r_j}, \frac{\vct u}{r_j} \right), 
\end{align*}
where $\vct u$ is a vector with indices  $k,m$ satisfying $k>j$, $m \in \mathcal{I}_{(j,k),\ell}$ and entries given by $u_{k,m}=2^{-\frac{k-j}{15}} x_{k,m}$, and $A$ is the diagonal matrix with entries given by $  2^{-\frac{k-j}{15}} \left(\frac{d_k}{d_j}\right)^{-\frac{1}{2}} $. Given this identity, the Lipschitz Hessian condition of $f_A$ essentially states that \footnote{Note that by definition, $ \mathcal{I}_{(j,j),\ell}$ is uniquely determined as $\{\ell\}$.} 
\begin{align}
&\sum_{\substack{k \geq j\\ \ m\in\mathcal I_{(j,k),\ell}}}\sum_{\substack{k' \geq j\\\ \ m'\in\mathcal I_{(j,k'),\ell}}}
2^{\frac{2(k+k'-2j)}{15}} \left(
\partial_{{k,m}}\partial_{{k',m'}}\widetilde f_{s_{j,\ell}}(x)
-
\partial_{{k,m}}\partial_{{k',m'}}\widetilde f_{s_{j,\ell}}(x')
\right)^2\nonumber \\
&\quad\leq
\frac{\rho^2 C_0^2}{C^2}
\Bigg[
\sum_{k\geq j} 2^{-\frac{2(k-j)}{15}}
\sum_{m\in\mathcal I_{(j,k),\ell}}
(x_{k,m}-x'_{k,m})^2
\Bigg].\label{ineq:16sum_ind}
\end{align}

We prove the needed smoothness condition by taking summation over the above inequality. Specifically, observe that
 \begin{align*}
 \|\nabla^2 f(x) &- \nabla^2 f(x')\|_{\mathrm{F}}^2 = \left\|\sum_{j,\ell}  \nabla^2\tilde f_{s_{j,\ell}}\!\left(x_{j,\ell}; \, \phi_{j,\ell}(x)\right)-\nabla^2\tilde f_{s_{j,\ell}}\!\left(x'_{j,\ell}; \, \phi_{j,\ell}(x')\right)\right\|_\textup{F}^2 \nonumber\\ =& \sum_{k,m} \sum_{k',m'}\left(\sum_{j,\ell} \partial_{{k,m}}\partial_{{k',m'}}\tilde f_{s_{j,\ell}}\!\left(x_{j,\ell}; \, \phi_{j,\ell}(x)\right)-\partial_{{k,m}}\partial_{{k',m'}}\tilde f_{s_{j,\ell}}\!\left(x'_{j,\ell}; \, \phi_{j,\ell}(x')\right)\right) ^2, 
 \end{align*}
where the terms inside the summation are non-zero only when $j\leq k,k'$, $m\in\mathcal I_{(j,k),\ell}$, and  $m'\in\mathcal I_{(j,k'),\ell}$. Consequently, for any fixed $k,k',m,m'$ and each $j$, at most one value of $\ell$ contributes to a non-zero term, and this only occurs when $j\leq k,k'$. 
 Applying the Cauchy-Schwarz inequality, each squared inner sum is therefore bounded by
 \begin{align*}
&\left(\sum_{j,\ell}  2^{\frac{2(k+k'-2j)}{15}}\left(\partial_{{k,m}}\partial_{{k',m'}}\tilde f_{s_{j,\ell}}\!\left(x_{j,\ell}; \, \phi_{j,\ell}(x)\right)-\partial_{{k,m}}\partial_{{k',m'}}\tilde f_{s_{j,\ell}}\!\left(x'_{j,\ell}; \, \phi_{j,\ell}(x')\right)\right) ^2\right)\\&\cdot\left(\sum_{j\leq \min\{k,k'\}}  2^{-\frac{2(k+k'-2j)}{15}}\right), 
 \end{align*}
where the scalar factor is upper bounded by $\frac{1}{1-2^{-\frac{4}{15}}}$. Therefore, by applying inequality \eqref{ineq:16sum_ind} and Cauchy-Schwarz inequality,
 \begin{align*}
 \|\nabla^2 f(x) - \nabla^2 f(x')\|_{\mathrm{F}}^2 &\leq \frac{\rho^2 C_0^2}{\left(1-2^{-\frac{4}{15}}\right)C^2} \sum_{j,\ell}
\Bigg[
\sum_{k\geq j} 2^{-\frac{2(k-j)}{15}}
\sum_{m\in\mathcal I_{(j,k),\ell}}
(x_{k,m}-x'_{k,m})^2
\Bigg]\\
&\leq \frac{\rho^2 C_0^2}{\left(1-2^{-\frac{4}{15}}\right)C^2} \sum_{k,m}
\Bigg[
\left(\sum_{j\leq k} 2^{-\frac{2(k-j)}{15}}\right)
(x_{k,m}-x'_{k,m})^2
\Bigg]\\
&\leq \frac{\rho^2 C_0^2}{\left(1-2^{-\frac{4}{15}}\right)\left(1-2^{-\frac{2}{15}}\right)C^2}\|x-x'\|^2. 
 \end{align*}
Hence, we have proved that the $\rho$-Lipschitz Hessian condition holds uniformly for our hard instance function $f$ defined for all $\tilde{H}$, $T$, and $s_{k,\ell}$, by choosing any universal constant $C\geq C_0/\sqrt{\left(1-2^{-\frac{4}{15}}\right)\left(1-2^{-\frac{2}{15}}\right)}$.

\subsection{Existence of $\tilde{H}$ for Matching the Hessian Condition}\label{app:existence_H}
We first prove the existence of matrix $\tilde{H}$ for the hard instance function $f$ specified in \eqref{eq:function-class} to be included in $\mathcal{F}_H$ for all choices of $s$ parameters. Note that due to the boundedness of the second order-differential of each $\tilde{f}_s$, there exists a neighborhood $\mathcal{H}$ of $H$, such that for any  sufficiently large $T$, the function $f$ becomes strongly convex for any choice of $\tilde{H}\in \mathcal{H}$. 
Concretely, through a direct evaluation, the operator norm of the Hessian of $\tilde f_{s_{j,\ell}}\!\left(x_{j,\ell}; \, \phi_{j,\ell}(x)\right)$ at any $x\in \mathbb{R}^d$ is upper bounded by $ A \rho r_j$ for a universal constant $A$.  Therefore, as a rough estimate through triangle inequality, the Hessian eigenvalues of $f$ are lower bounded by 
$\tilde{H}_{\min}-A \rho \sum_j r_j$, 
where $\tilde{H}_{\min}$ denotes the minimum eigenvalue of $\tilde{H}$. Recall that we assumed $H_0>M$, we have that $\tilde{H}_{\min}-M\geq (H_0-M)/2$ for any $\tilde{H}$ belonging to the hyperball (under the Frobenius norm) centered at $H$ with radius $(H_0-M)/2$, and we denote this neighbourhood as $\mathcal{H}$. 
Recall the construction of $r_j$, all functions $f$ for all $\tilde{H}$ within this neighbourhood satisfies strong convexity 
when $T\geq {2^6 A^6\rho^4 \left(\sum_j d_j^{-\frac{1}{10}} H_j^{\frac{1}{10}}\right) ^6  \left(\sum_j(d_j/H_j)^{\frac{3}{5}}\right) }/{(H_0-M)^6}$.
Under this condition, the global minimizer of $f$ is unique, and we denote it by $x^*_{\tilde{H}}$. 

We consider the function $\Delta(\tilde{H})=H-\nabla^2 f(x^*_{\tilde{H}})$, which captures the Hessian error towards the targeted condition at the global minimizer. We show that the map $U(\tilde{H}):=\tilde{H}+\Delta(\tilde{H})$ is a contractive self-map on the compact closure of the above neighborhood $\mathcal{H}$, therefore the unique fixed point principle  can be applied.

First, note that the gradient norm satisfies $||\nabla f(0)||_2 
=\frac{\rho}{C}\sqrt{\sum_j d_jr_j^4}$. Hence, by strong convexity, the norm of the global minimizer $||x^*_{\tilde{H}}||_{2}$ is upper bounded by $\frac{\rho}{CM}\sqrt{\sum_j d_jr_j^4}$. Recall the definition of $r_j$ and the Lipschitz Hessian condition. This implies that $\tilde{H}+\Delta(\tilde{H})$ is uniformly bounded within a hypersphere (under the Frobenius norm) centered at $H$ with radius $\frac{\rho^2}{CM}\sqrt{\sum_j d_jr_j^4}$,  which converges to $0$ as $T\rightarrow \infty$. Therefore,  by the definition of neighborhood $\mathcal{H}$,  the constructed map $U$ is a selfmap on its closure when we further have $T\geq 8{\rho^4 \left(\sum_j d_j^{\frac{3}{5}} H_j^{\frac{2}{5}}\right) ^{\frac{3}{2}}  \left(\sum_j(d_j/H_j)^{\frac{3}{5}}\right) }/\left(C^3M^3{(H_0-M)^3}\right)$. 

Next, consider any pair of matrices $\tilde{H}_1, \tilde{H}_2\in\mathcal{H}$. Through a direct evaluation, the gradient norm of the function $f$ defined by $\tilde{H}=\tilde{H}_2$ at the global minimizer $x^*_{\tilde{H}_1}$ 
 is bounded by 
$\left\|\left(\tilde{H}_1-\tilde{H}_2\right) x^*_{\tilde{H}_1}\right\|_2\leq \left\|\tilde{H}_1-\tilde{H}_2\right\|_{\textup{F}}\cdot \left\|x^*_{\tilde{H}_1}\right\|_2 $. Therefore, by strong convexity, the distance between the corresponding minimizers satisfies $\left\|x^*_{\tilde{H}_1}-x^*_{\tilde{H}_2}\right\|_2\leq \frac{1}{M}\left\|\tilde{H}_1-\tilde{H}_2\right\|_{\textup{F}}\cdot \left\|x^*_{\tilde{H}_1}\right\|_2 $. Then,  by Lipschitz Hessian, we have that $\left\|U(\tilde{H}_1)-U(\tilde{H}_2)\right\|_{\textup{F}}\leq \frac{\rho}{M}\left\|\tilde{H}_1-\tilde{H}_2\right\|_{\textup{F}}\cdot \left\|x^*_{\tilde{H}_1}\right\|_2 $. Since the multiplicative factor $\frac{\rho}{M} \left\|x^*_{\tilde{H}_1}\right\|_2 $ 
 converges uniformly to zero as $T\rightarrow \infty$ as we have proved earlier, the constructed map $U$ is  contractive for sufficiently large $T$. Specifically, $U$ is a contractive selfmap over the compact $\mathcal{H}$ when $T$ further satisfies $T\geq 2  {\rho^4 \left(\sum_j d_j^{\frac{3}{5}} H_j^{\frac{2}{5}}\right) ^{\frac{3}{2}}  \left(\sum_j(d_j/H_j)^{\frac{3}{5}}\right) }/\left(C^3M^6\right) $. As a side consequence, the above analysis also implies the existence of a threshold $T_0(\rho,M,R,H)$ such that for all $T\geq T_0$, we have $\left\|x^*_{\tilde{H}}\right\|_2\leq R$ for all $\tilde H\in\mathcal{H}$, which guarantees the bounded distance to optimum assumption. 
 

To summarize, given the properties established above, when $T$ is lower bounded by a threshold that only depends on $\rho, M, R$, and $H$, Edelstein's Fixed Point Theorem (\cite{Edelstein62}) implies the existence of a unique fixed point $\tilde{H}$ such that $U(\tilde{H})=\tilde{H}$. This is equivalent to 
$\Delta(\tilde{H})=0$, which implies that the resulting function $f$ belongs to  $\mathcal{F}_{H}$.  

\subsection{Quadratic approximation}\label{app:q_approx}  

We first present a general quadratic approximation bound. For brevity, let $\vct s$ denote the collection of all such indicators. Then for any joint distribution over $\vct s$, we prove the following inequality  for sufficiently large $T$. 
\begin{align}
E_{\vct s}[f(x)]-f^* \geq \sum_{{j,\ell}} \frac{\rho^2 r_j^4}{C^2 H_j}\,
\left(2\,\mathbb{P}[s_{j,\ell}=0]\mathbb{P}[s_{j,\ell}=1]-\frac{1}{16}\right), 
\label{ineq:app:qapp}
\end{align}
where $f^*$ denotes the common global minimum of $f$ for any given $\vct s$. 
By viewing the above joint distribution of $\vct s$ as a posterior distribution of $\vct s$  in a Bayes setting after any given sampling points and results in the first $T-1$ iterations, the above equations states that the expected simple regret can be characterized as a linear combination of terms that each only depends on the individual estimation accuracies of each $s_{j,\ell}$ entry. 
\begin{proof}[Proof of inequality \eqref{ineq:app:qapp}]
We prove the inequality for the regime where $f\in \mathcal{F}_H$, which holds for any $T$ greater than the thresholds specified in Appendix \ref{app:existence_H}. First, note that $E_{\vct s}[f(x)]-f^*$ is a strongly convex function whose unique global minimum point  lies within the convex hull of the global minimum points of individual instances of $f$. We denote its global minimum point by $x^*_{P_{\vct s}}$, and $\|x^*_{P_{\vct s}}\|$ upper bounded by the L2 norm of the global minimum point of any function $f$ within this hard instance class, which is in turn upper bounded by $r(T):=\frac{\rho}{CM}\sqrt{\sum_j d_jr_j^4}$, as we proved in Appendix \ref{app:existence_H}.

Consider the Lipschitz Hessian Condition 
and the local Hessian condition induced by  $\mathcal{F}_H$, 
\begin{align*}
\left|f(x)- x^\intercal \nabla f(0)- \frac{1}{2}x^\intercal H x\right|\leq \frac{\rho}{6}\|x\|_2^3+\frac{\rho}{2}\|x^*\|_2^3. 
\end{align*}
We have 
\begin{align*}
f^*\leq f(-H^{-1}\nabla f(0))\leq - \frac{1}{2} \sum_j \frac{\rho^2d_jr_j^4}{C^2 H_j}+ \frac{2\rho}{3}|r(T)|^3, 
\end{align*}
where we applied a direct evaluation of $\nabla f(0)$, and that $\|H^{-1}\nabla f(0)\|_2\leq \|\nabla f(0)\|_2/M$. Furthermore, 
\begin{align*}
E_{\vct s}[f(x)]&\geq x^\intercal E_{\vct s}[\nabla f(0)]- \frac{1}{2}x^\intercal H x- \frac{\rho}{6}\|x\|_2^3-\frac{\rho}{2}\|x^*\|_2^3\nonumber\\
&\geq  - \frac{1}{2}E_{\vct s}[\nabla f(0)]^\intercal H^{-1} E_{\vct s}[\nabla f(0)]- \frac{\rho}{6}\|x\|_2^3-\frac{\rho}{2}\|x^*\|_2^3\nonumber\\
&\geq - \frac{1}{2} \sum_{j,\ell} \frac{\rho^2 r_j^4}{C^2 H_j}(\mathbb{P}[s_{j,\ell}=0]-\mathbb{P}[s_{j,\ell}=1])^2- \frac{\rho}{6}\|x\|_2^3-\frac{\rho}{2}|r(T)|^3. 
\end{align*}
    Therefore, the LHS of  inequality \eqref{ineq:app:qapp}, which is lower bounded by its evaluation at $x^*_{P_{\vct s}}$, is characterized by the following inequality.
    \begin{align*}
E_{\vct s}[f(x)]-f^*&\geq 2\sum_{j,\ell} \frac{\rho^2 r_j^4}{C^2 H_j}\mathbb{P}[s_{j,\ell}=0]\mathbb{P}[s_{j,\ell}=1] - \frac{4\rho}{3}|r(T)|^3, 
\end{align*}
Note that when $T$ is sufficiently large, explicitly,  $T
\geq
\frac{64^3
\rho^4
\left(\sum_j d_j^{3/5}H_j^{2/5}\right)^{9/2}
}{27C^3M^9
\left(\sum_j(d_j/H_j)^{3/5}\right)^2},
$ the lower order term $\frac{4\rho}{3}|r(T)|^3$ is dominated by the high-order coefficient $\sum_{j,\ell} \frac{\rho^2 r_j^4}{C^2 H_j}$. Hence, the needed inequality is implied.  
\end{proof}
Finally, the needed quadratic characterization provided in inequality \eqref{ineq:quad_main} is obtained by taking expectation over inequality \eqref{ineq:app:qapp} over posterior distributions. 

\subsection{Proof of dual condition}\label{App:sub_dual} 
We prove the inequality for a general class of grouped spectrum, where $H_0,H_1...,$ are arbitrary positive values satisfying $H_j\geq 2H_{j-1}$, when the dimensionality satisfies $d_j/ d_{j-1}\geq 1$.  
This directly implies the dual condition in the settings of Section \ref{subsec:dyadic_lower} as the dimensionality constraint is implied by divisibility. We show,  
by induction over the number of spectral groups, denoted by $D$, that the inequality holds
for any $C\geq \pi$. 

The proof follows from a piecewise-linear upper bound on the base perturbation $$\left|\widetilde f_s(y;y_0)\right|
\leq \frac{\rho}{C}
\min\left\{y_0^2|y|, \frac{\pi}{2} y_0^3\right\}. $$
When $D=1$, the above inequality bounds all individual terms as follows.
\begin{align*} \left| \widetilde f_{s_{0,\ell}} \left(x_{0,\ell};\phi_{0,\ell}(x)\right) \right|^2 &\leq \frac{\pi^2}{4C^2t_0}. \end{align*}
Then the needed statement follows by direct evaluation. Now assume the inequality holds for $D=D_0$, we provide a proof for $D=D_0+1$. 

First, note that both sides of the desired inequality can be split into partial sums indexed by $\ell_0$, where each partial sum collects all pairs $j,\ell$ satisfying $\ell \in\mathcal I_{(0,j),\ell_0}.$ Therefore, it suffices to prove the inequality separately for each corresponding pair of partial sums. Within each pair associated with a fixed $\ell_0$, we prove the inequality by considering two possible regimes. 

Suppose that  $\phi_{0,\ell_0}(x)=0$. The \((0,\ell_0)\)-term vanishes, and the corresponding partial sum
contains only indices with \(j>0\). Applying the induction hypothesis to these
remaining \(D_0\) groups with effective sample budget \(T-t_0\),  we directly obtain
\[
T
\sum_{\substack{j>0}}\sum_{\ell\in\mathcal I_{(0,j),\ell_0}}
\frac{\rho^2r_j^4}{H_j}
\left(
\widetilde f_{s_{j,\ell}}
\!\left(x_{j,\ell};\phi_{j,\ell}(x)\right)
\right)^2
\leq
\frac{T}{T-t_0}
\sum_{\substack{j>0}}\sum_{\ell\in\mathcal I_{(0,j),\ell_0}}
\frac{\rho^2r_j^4}{2H_j}, 
\]
where the RHS exactly equals the corresponding partial sum required in the induction step, by the definitions of \(t_j\) and \(r_j\).

Otherwise, we have $\phi_{0,\ell_0}(x)>0$. In this regime, 
\begin{align*} \left| \widetilde f_{s_{0,\ell_0}} \left(x_{0,\ell_0};\phi_{0,\ell_0}(x)\right) \right|^2 &\leq \frac{\pi^2}{2C^2t_0} \left(1-\frac{4}{\pi^2r_0^2} \sum_{j>0} \sum_{\ell\in\mathcal I_{(0,j),\ell_0}} \frac{x_{j,\ell}^2}{2^{j/5}(d_j/d_0)^{1/2}}\right),
\end{align*}
and for any $j>0$,
\begin{align*}
\left| \widetilde f_{s_{j,\ell}} \left(x_{j,\ell};\phi_{j,\ell}(x)\right) \right|^2 &\leq \frac{x_{j,\ell}^2}{C^2t_jr_j^2}.\end{align*}
Therefore, for each $j>0$, the corresponding terms on the left-hand side of the
dual inequality are bounded by quadratic expressions with positive
coefficients. By our initial bounded assumption on $d_j/d_{j-1}$, this positive contribution is absorbed by the corresponding negative quadratic coefficient in the \((0,\ell_0)\)-term. Consequently, the overall contribution to the left-hand side of
the dual inequality from the fixed block indexed by \(\ell_0\) is
upper bounded by $T \frac{\rho^2 r_0^4}{H_0} \frac{\pi^2}{2C^2t_0}$. Similar to first case, the desired inequality is then proved by direct evaluation. 




\subsection{Proof of the Theorem}

    To provide the proof for the general case, we construct the hard instances in a similar approach, except for setting some of the global minimum entries be zero to effectively enforce a divisibility condition. Specifically, for any symmetric $H\succeq MI$, recall that $d_k$ denote the number of its eigenvalue in the interval \([M \cdot 2^k, M \cdot 2^{k+1})\),  counting multiplicities. We first prove the existence of a universal constant $c>0$, such that  
\begin{align}\label{ineq:f5_xx1}
\liminf_{T\rightarrow\infty} \mathcal{R}(T ; H) \cdot T^{\frac{2}{3}}\geq c R'(H)\triangleq c{\rho^{\frac{2}{3}}}\left(\sum_{k=1}^{\lfloor\log_2(H_{\max}/M)\rfloor} \left(\frac{d_k}{M \cdot 2^k}\right)^{\frac{3}{5}}\right)^{\frac{5}{3}} .
\end{align}
    Note that compared to the desired lower bound, the above inequality incorporates all terms except for $k=0$, which can be addressed separately. 

 The analysis for the above inequality can be obtained by constructing hard instances leveraging the designs in the divisible case considered earlier. 
  Specifically, consider the non-trivial case where $H_{\max}\geq 2M$, we set the dependency of the hard instance function on a subset of entries of $x$ in an eigenbasis of $H$ by defining dimension parameters $\bar{d}_1,...,\bar{d}_{\lfloor\log_2(H_{\max}/M)\rfloor}$, such that each $\bar{d}_k$ is the largest element in $\{0,1,...,d_{k}\}$ that is divided by all non-zero elements in $\bar{d}_1,...,\bar{d}_{k-1}$. 
  
  Let $\bar{H}$ denote the symmetric matrix sharing the same eigenbasis of $H$, obtained by replacing each eigenvalue each eigenvalue $H_i$ with $M\,2^{\left\lfloor \log_2(H_i/M) \right\rfloor+1}$, and let the entries of $x$ under this eigenbasis associated with the eigenvalue $M\,2^{k+1}$ of $\bar H$ be denoted by $x_{k,0},...,x_{k,d_k-1}$. We define the modulation functions $\phi_{j,\ell}$ to be dependent on the subset of entries $x_{k,\ell}$ where $\ell<\bar{d}_k$, and we let $\bar{x}$ be the vector of such entries. Specifically, under the natural partition of indices specified in  \cref{app:existence_H},  
  we let $\phi_{j,\ell}(\bar{x})$ be defined as
\[
  \phi_{j,\ell}(\bar{x}) := \bar{r}_j \cos^2 \Bigg( \min \Bigg\{ \frac{1}{\bar{r}_j} \cdot \sqrt{ \sum_{k>j} \sum_{m \in \mathcal{I}_{(j,k),\ell}} \frac{x_{k,m}^2}{ 2^{\frac{k-j}{5}} \left(\frac{\bar{d}_k}{\bar{d}_j}\right)^{\frac{1}{2}} } }, \frac{\pi}{2} \Bigg\} \Bigg),
\]
where $\bar{r}_k=\rho^{-1/3} \bar{t}_k^{-1/6} $, $\bar{t}_k=\frac{(\bar{d}_k/H_k)^{\frac{3}{5}}T}{\sum_j(\bar{d}_j/H_j)^{\frac{3}{5}}}$, 
  we can find a choice of $\tilde{H}$ such that the following function  is in $\mathcal{F}_{\bar{H}}$  for sufficiently large $T$, where $\tilde{f}_s$ 
  is defined in Section \ref{subsec:dyadic_lower}. 
  \begin{align}
\bar{f}(x)
&= \frac{1}{2} x^{\intercal} \tilde H x
+ \sum_{j=1}^{\left\lfloor\log_2\left(\frac{H_{\max}}{M}\right)\right\rfloor}
  \sum_{\ell=0}^{\bar{d}_j-1}
  \tilde f_{s_{j,\ell}}\!\left(x_{j,\ell}; \, \phi_{j,\ell}(\bar{x})\right).
\label{eq:function-classx}
\end{align}
Furthermore, as shown in \cref{app:existence_H}, when $T$ is lower bounded by a threshold that only depends on $\rho, M$, and $R$, we can choose $\tilde H$ be a matrix sharing the same eigenbasis of $\bar{H}$, such that Assumption 2.2 is strengthened to $\sqrt{2}M$-strong convexity, and Assumption 2.3 is strengthened to $\|x^*\|\leq R/\sqrt{2}$. Upon such instances, an entry-wise scaling of each $x_{j,\ell}$ by a factor of $\left(\bar{H}_j/{H_j}\right)^{0.5}$ creates hard instances in $\mathcal{F}_{{H}}$ while maintaining the sample complexity lower bounds, which indicates the following bound for a universal constant $c$. 
\begin{align}\label{ineq:f5_xx2}
\liminf_{T\rightarrow\infty} \mathcal{R}(T ; H) \cdot T^{\frac{2}{3}}\geq 2c{\rho^{\frac{2}{3}}}\left(\sum_{k=1}^{\lfloor\log_2(H_{\max}/M)\rfloor} \left(\frac{\bar{d}_k}{M \cdot 2^k}\right)^{\frac{3}{5}}\right)^{\frac{5}{3}}, 
\end{align}
where the RHS is exactly within a universal constant factor of the bounds in inequality \eqref{ineq:f5_xx1}. 

Compared to the desired lower bound in Theorem \ref{thm:lower_bound}, a hard instance class can be constructed for the missing term in a similar approach, except that the 1D instance ensures simultaneous minimization of the function value and the second order derivative. Specifically, let $$h_s(z)\triangleq 
      \frac{1}{16\sqrt{T}}\int_1^3
      \left|{sz} \left(\rho\sqrt{T}/2\right)^{1/3}-t\right|\cos^2\!\left(\frac{\pi t}{2}\right)\,dt, $$
and the hard instance class defined as 
  \begin{align}
{f}_{\boldsymbol{s}}(x)
&= \frac{1}{2} x^{\intercal} H x
+  \sum_{\ell=0}^{\bar{d}_0-1}h_{s_{0}}\left(x_{0,\ell} \sqrt{H_{0,\ell}/M} \right),
\end{align}
where $\boldsymbol{s}\in\{\pm 1\}^{d_0}$ and $H_{0,\ell}$ are the eigenvalues of $H$ correspondent to $x_{0,\ell}$. This hard instance class implies a lower bound on $ \mathcal{R}(T ; H) $ of $ 2c{\rho^{\frac{2}{3}}}\frac{\bar{d}_0}{M }/T^{\frac{2}{3}}$ for sufficiently large $T$. Therefore, the theorem is proved by combining this result with inequality \eqref{ineq:f5_xx2}. 

  
\section{Optimality of SGE as a Gradient Estimator}
In this appendix, we formally establish the universal optimality of the proposed SGE.
\label{app:gradient_optimality}
\begin{corollary}
\label{cor:grad_lower_bound}
Fix any positive definite matrix $\hat{H}$ and any query point $x_B$. There exists a universal constant $c>0$ such that, for any gradient estimator $\hat{g}$ constructed using $n$ (possibly adaptively) noisy oracle queries with i.i.d standard Gaussian noise, 
the worst case $\hat H^{-1}$-risk over all objective functions $f$ satisfying ~\cref{ass:lipschitz-hessian}-~\cref{ass:bounded-opt} is lower bounded by:
\begin{equation*}
    \sup_{f} \mathbb{E}\left[ (\hat{g} - \nabla f(x_B))^\top \hat{H}^{-1} (\hat{g} - \nabla f(x_B)) \right]
    \ge c \cdot \frac{\rho^{\frac{2}{3}}}{{n^{\frac{2}{3}}} }\left(\sum_{k=0}^{\lfloor\log_2(\hat{H}_{\max}/\hat{H}_{\min})\rfloor} \left(\frac{\hat{d}_k}{\hat{H}_{\min} \cdot 2^k}\right)^{\frac{3}{5}}\right)^{\frac{5}{3}}
\end{equation*}
for sufficiently large $n$, 
where $\hat{H}_{\max}$, $\hat{H}_{\min}$ are the largest and smallest eigenvalues of $\hat{H}$, and $\hat{d}_k$ is the number of eigenvalues in the interval $[\hat{H}_{\min} \cdot 2^k, \hat{H}_{\min} \cdot 2^{k+1})$.
\end{corollary}
\begin{proof} 



We first consider the special case $x_B=0$ and $\widehat H\succeq MI$. 
For any such $\widehat H$ and all sufficiently large $n$, the hard-instance construction used in the proof of \cref{thm:lower_bound} yields a subclass of $\mathcal F_{\widehat H}$ such that, for the output $x$ of any adaptive algorithm using $n$ noisy oracle queries,
\[
    \mathbb E\!\left[f(x)-f^\star\right]
    \geq c\,R(\widehat H)n^{-2/3},
\]
where $c>0$ is a universal constant and the expectation is taken over the stochastic oracle noise and the uniform prior over the hard instances.

Now fix any gradient estimator $\hat{g}$ constructed from these $n$ oracle queries, and use it in the clipped Newton refinement step of \cref{alg:_main} with $x_B=0$ and Hessian matrix $\hat{H}$. 
Let
\[
S_{\hat{H}}
:=
\mathbb{E}\!\left[
(\hat{g}-\nabla f(0))^\top
\hat{H}^{-1}
(\hat{g}-\nabla f(0))
\right]
\]
denote its $\hat{H}^{-1}$-risk. Since $\hat{H}\succeq MI$, \cref{pp:ptech1} applies and, after taking expectation over the oracle randomness, gives
\begin{align*}
\mathbb{E}\!\left[f(x)-f^\star\right]
\leq\;&
S_{\hat{H}}
\left(
1+\frac{\epsilon_H}{M}
\right)
+
2\frac{\epsilon_H\|\nabla f(0)\|_2^2}{M^2}
\nonumber\\
&\quad+
\left(
6+\frac{\epsilon_H}{M}
\right)
\frac{\rho\|\nabla f(0)\|_2^3}{M^3},
\label{eq:grad-risk-to-regret}
\end{align*}
where
\[
\epsilon_H
:=
\left\|
\hat{H}-\nabla^2 f(0)
\right\|_{\mathrm F}.
\]

Combining the preceding simple-regret lower bound with the upper bound from \cref{pp:ptech1}, we obtain
\begin{align}
&S_{\widehat H}
\left(
1+\frac{\epsilon_H}{M}
\right)
+
2\frac{\epsilon_H\|\nabla f(0)\|_2^2}{M^2}
+
\left(
6+\frac{\epsilon_H}{M}
\right)
\frac{\rho\|\nabla f(0)\|_2^3}{M^3}
\nonumber\\
&\hspace{4cm}
\geq
c\,R(\widehat H)n^{-2/3}.
\label{eq:risk-regret-reduction}
\end{align}

For the hard-instance family above, \cref{app:existence_H} gives
\[
    \|\nabla f(0)\|_2
    =
    \frac{\rho}{C}
    \left(\sum_j d_j r_j^4\right)^{1/2},
    \qquad
    \|x^\star\|_2
    \leq
    \frac{\rho}{CM}
    \left(\sum_j d_j r_j^4\right)^{1/2}.
\]
Together with the choice of radii in the hard-instance construction, these bounds imply, for fixed $\hat H$,
\[
    \|\nabla f(0)\|_2 = O(n^{-1/3}),
    \qquad
    \|x^\star\|_2 = O(n^{-1/3}).
\]
Since $f\in\mathcal F_{\hat H}$, we have
$\nabla^2 f(x^\star)=\hat H$. Therefore, by the Lipschitz Hessian
condition,
\[
    \epsilon_H
    =
    \|\hat H-\nabla^2 f(0)\|_{\textup{F}}
    \leq
    \rho\|x^\star\|_2
    =
    O(n^{-1/3}).
\]

Substituting these bounds into \eqref{eq:risk-regret-reduction}, the two
remainder terms are $O(n^{-1})$, while
$1+\epsilon_H/M=1+o(1)$. Hence,
\[
    S_{\hat H}(1+o(1))
    \geq
    cR(\hat H)n^{-2/3}-O(n^{-1}).
\]
Since $n^{-1}=o(n^{-2/3})$, for all sufficiently large $n$,
\[
    S_{\hat H}
    \geq
    c'R(\hat H)n^{-2/3}
\]
for a universal constant $c'>0$. This proves the desired lower bound
for the special case $x_B=0$ and $\hat H\succeq MI$.

We now remove the restrictions $x_B=0$ and $\hat H\succeq MI$.
For an arbitrary query point $x_B$, we apply the preceding hard-instance
construction after translating its center from the origin to $x_B$.
For a general positive-definite $\hat H$, we further add a fixed, known
quadratic function to each translated hard instance so that the resulting
objectives satisfy \cref{ass:lipschitz-hessian}-\cref{ass:bounded-opt}.

Neither modification changes the underlying gradient-estimation difficulty.
The translation only changes the coordinate system, while the added
quadratic term is known and can therefore be subtracted from every oracle
observation. Specifically, if $\bar f=f+q$ for a known quadratic function
$q$, then
\[
    \hat g-\nabla \bar f(x_B)
    =
    \bigl(\hat g-\nabla q(x_B)\bigr)-\nabla f(x_B),
\]
so an estimator of $\nabla \bar f(x_B)$ induces an estimator of
$\nabla f(x_B)$ with the same $\hat H^{-1}$-estimation error.
Hence the special-case lower bound above carries over to the translated
and quadratically compensated hard-instance family. Therefore,
for all sufficiently large $n$,
\[
    \sup_f
    \mathbb{E}\!\left[
        (\hat g-\nabla f(x_B))^\top
        \hat H^{-1}
        (\hat g-\nabla f(x_B))
    \right]
    \geq
    c'R(\hat H)n^{-2/3},
\]
which proves the claim for arbitrary $x_B$ and positive definite $\hat H$. \end{proof}

The lower bound in \cref{cor:grad_lower_bound} establishes that the estimation guarantee in \cref{thm:upper_bound_g} is asymptotically optimal in the small-gradient regime, where $\|\nabla f(x_B)\|\to 0$. In this regime, the upper bound presented in the main text directly matches the sample-complexity lower bound derived in this appendix.

We further demonstrate that the lower bound in \cref{cor:grad_lower_bound} is attainable beyond the small-gradient regime. Our approach employs a rough entrywise gradient estimate to locally compensate for the objective's linear component. By applying the stochastic gradient estimator to this compensated function, which significantly reduces the effective gradient, we directly establish the tightness of the lower bound in the claimed order.
\begin{algorithm}[h]
   \caption{CompensatedGradEst}
   \label{alg:compensated_gradest}
\begin{algorithmic}
   \STATE // Compensated two-stage gradient estimator;
   \STATE {\bfseries Input:} $x_B, n_1, n_2, r_1, r_2$
   \hfill //$x_B$: query point; $n_1,n_2$: sample budgets; $r_1,r_2$: sampling radii. Return $\hat{g}$ as an estimator of the target quantity at $x_B$
   \STATE Obtain $\hat{g}^{(1)}$ by invoking ~\cref{alg:entrywise_gradest} at $x$ using $n_1$ samples and radius $r_1$
   \STATE Define the locally compensated function
   \[
      \tilde f_x(u) := f(x+u)-f(x)-\langle \hat g^{(1)},u\rangle
   \]
   \STATE Obtain $\hat{g}^{(2)}$ by invoking ~\cref{alg:groupedest} at $x$ on function $\tilde{f}$ using $n_2$ samples and radius $r_2$
   \STATE {// Note: Each query to $\tilde{f}(y)$ is implemented as $f(x+u)-f(x)-\langle \hat g^{(1)},u\rangle$}
   \STATE {\bfseries Return} $\hat{g}=\hat{g}^{(1)}+\hat{g}^{(2)}$
\end{algorithmic}
\end{algorithm}
\begin{theorem}[Achievability via compensated gradient estimation]
\label{thm:compensated_achievability}
For any positive-definite matrix $\widehat H$, any query point $x_{\mathrm B}$, and all sufficiently large $n$, there exists a choice of $(n_1,n_2,r_1,r_2)$ with $n_1+n_2=n$ such that \cref{alg:compensated_gradest} returns an estimator $\widehat g$ for which the following holds uniformly over all functions $f$ satisfying the $\rho$-Lipschitz Hessian condition:
\begin{equation}
\mathbb{E}\left[
(\hat{g} - \nabla f(x_B))^\top
\hat{H}^{-1}
(\hat{g} - \nabla f(x_B))
\right]
\le
C \cdot
\frac{\rho^{\frac{2}{3}}}{n^{\frac{2}{3}}}
\left(
\sum_{k=0}^{\left\lfloor
\log_2\left(\hat{H}_{\max}/\hat{H}_{\min}\right)
\right\rfloor}
\left(
\frac{\hat{d}_k}
{\hat{H}_{\min} \cdot 2^k}
\right)^{\frac{3}{5}}
\right)^{\frac{5}{3}}.
\end{equation}
where $\hat H_{\max}$, $\hat H_{\min}$, and $\hat d_k$ are defined as in \cref{cor:grad_lower_bound}.
Consequently, the lower bound in \cref{cor:grad_lower_bound} is attainable up to a universal constant factor.
\end{theorem}
\begin{proof}
Fix $\widehat H$ and $x_{\mathrm B}$ as in the theorem. 
The proof follows the two-stage construction in
\cref{alg:compensated_gradest}: an entry-wise estimate is first used to remove the linear component of the objective, after which \cref{thm:upper_bound_g} is applied to the compensated function.

Choose $n_1$ and $n_2$ as constant fractions of the total sample budget $n$, with $n_1+n_2=n$. 
For sufficiently large $n$, both sample budgets satisfy the requirements of \cref{thm:entrywise_risk} and \cref{thm:upper_bound_g}.



Let $\widehat{\vct g}^{(1)}$ denote the entry-wise gradient estimate at $\vct x_{\mathrm B}$ obtained using $n_1$ samples and the parameter choice in \cref{thm:entrywise_risk}.
Applying \cref{thm:entrywise_risk} with $\widehat H=I_d$ gives
\[
    \mathbb{E}\!\left[
        \left\|
            \widehat{\vct g}^{(1)}
            -
            \nabla f(\vct x_{\mathrm B})
        \right\|_2^2
    \right]
    \leq
    C_1
    \frac{\rho^{2/3}d^{5/3}}{n_1^{2/3}},
\]
where $C_1>0$ is a universal constant.

Following \cref{alg:compensated_gradest}, define the compensated function
\[
    \widetilde f_{\vct x_{\mathrm B}}(\vct u)
    :=
    f(\vct x_{\mathrm B}+\vct u)
    -
    f(\vct x_{\mathrm B})
    -
    \left\langle
        \widehat{\vct g}^{(1)},\vct u
    \right\rangle,
    \qquad
    \vct u\in\mathbb{R}^d.
\]
Then
\[
    \nabla \widetilde f_{\vct x_{\mathrm B}}(\vct 0)
    =
    \nabla f(\vct x_{\mathrm B})
    -
    \widehat{\vct g}^{(1)}.
\]
Thus, the gradient-dependent term in \cref{thm:upper_bound_g} is controlled by the first-stage estimate:
\[
    \mathbb{E}\!\left[
        \left\|
            \nabla \widetilde f_{\vct x_{\mathrm B}}(\vct 0)
        \right\|_2^2
    \right]
    \leq
    C_1
    \frac{\rho^{2/3}d^{5/3}}{n_1^{2/3}}.
\]
Moreover, for every realization of $\widehat{\vct g}^{(1)}$, subtracting a constant and a linear function does not change the Hessian. 
Hence, $\widetilde f_{\vct x_{\mathrm B}}$ satisfies the same $\rho$-Lipschitz Hessian condition as $f$.


The second-stage oracle evaluations for the compensated function can
be implemented using the original noisy function-value oracle.
Conditional on $\widehat{\vct g}^{(1)}$, define
\[
    \widetilde y(\vct u)
    :=
    y(\vct x_{\mathrm B}+\vct u)
    -
    \left\langle
        \widehat{\vct g}^{(1)},\vct u
    \right\rangle.
\]
Then
\[
    \widetilde y(\vct u)
    =
    \widetilde f_{\vct x_{\mathrm B}}(\vct u)
    +
    f(\vct x_{\mathrm B})
    +
    w.
\]
The additive constant $f(\vct x_{\mathrm B})$ cancels in the
symmetric finite differences used by \cref{alg:groupedest}.
Moreover, using fresh second-stage observations and subtracting the
known linear term leave the additive-noise assumptions unchanged.

Apply \cref{alg:groupedest} to $\widetilde f_{\vct x_{\mathrm B}}$ at $\vct u=\vct 0$ using $n_2$ samples and the parameter choice guaranteed by \cref{thm:upper_bound_g}.
Let $\widehat{\vct g}^{(2)}$ denote the resulting estimate of $\nabla\widetilde f_{\vct x_{\mathrm B}}(\vct 0)$.

Conditioning on $\widehat{\vct g}^{(1)}$ and then taking expectation,
\cref{thm:upper_bound_g} gives
\[
\begin{aligned}
&\mathbb{E}\!\left[
    \left(
        \widehat{\vct g}^{(2)}
        -
        \nabla\widetilde f_{\vct x_{\mathrm B}}(\vct 0)
    \right)^{\intercal}
    \widehat H^{-1}
    \left(
        \widehat{\vct g}^{(2)}
        -
        \nabla\widetilde f_{\vct x_{\mathrm B}}(\vct 0)
    \right)
\right]
\\
&\qquad\leq
C_2
\frac{\rho^{2/3}}{n_2^{2/3}}
\left(
    \sum_{k=0}^{\left\lfloor
        \log_2\left(
            \widehat H_{\max}/\widehat H_{\min}
        \right)
    \right\rfloor}
    \left(
        \frac{\widehat d_k}
        {\widehat H_{\min}2^k}
    \right)^{3/5}
\right)^{5/3}
\left(
    1+
    \mathbb{E}\!\left[
        \left\|
            \nabla\widetilde f_{\vct x_{\mathrm B}}(\vct 0)
        \right\|_2^2
    \right]
    \left(
        \frac{1}{n_2\rho^2}
    \right)^{1/3}
\right).
\end{aligned}
\]


The final estimator returned by \cref{alg:compensated_gradest} is
\[
    \widehat{\vct g}
    :=
    \widehat{\vct g}^{(1)}
    +
    \widehat{\vct g}^{(2)}.
\]
By the definition of $\widetilde f_{\vct x_{\mathrm B}}$,
\[
    \widehat{\vct g}
    -
    \nabla f(\vct x_{\mathrm B})
    =
    \widehat{\vct g}^{(2)}
    -
    \nabla\widetilde f_{\vct x_{\mathrm B}}(\vct 0).
\]

Combining the preceding bound with the first-stage estimate gives
\[
\begin{aligned}
&\mathbb{E}\!\left[
    \left(
        \widehat{\vct g}
        -
        \nabla f(\vct x_{\mathrm B})
    \right)^{\intercal}
    \widehat H^{-1}
    \left(
        \widehat{\vct g}
        -
        \nabla f(\vct x_{\mathrm B})
    \right)
\right]
\\
&\qquad\leq
C_2
\frac{\rho^{2/3}}{n_2^{2/3}}
\left(
    \sum_{k=0}^{\left\lfloor
        \log_2\left(
            \widehat H_{\max}/\widehat H_{\min}
        \right)
    \right\rfloor}
    \left(
        \frac{\widehat d_k}
        {\widehat H_{\min}2^k}
    \right)^{3/5}
\right)^{5/3}
\left(
    1+
    C_1
    \frac{d^{5/3}}
    {n_1^{2/3}n_2^{1/3}}
\right).
\end{aligned}
\]

Since $n_1$ and $n_2$ are constant fractions of $n$,
\[
    \frac{d^{5/3}}
    {n_1^{2/3}n_2^{1/3}}
    =
    O\!\left(\frac{d^{5/3}}{n}\right),
    \qquad
    \frac{1}{n_2^{2/3}}
    =
    O\!\left(\frac{1}{n^{2/3}}\right).
\]
Thus, for sufficiently large $n$, the additional factor is bounded by a universal constant. 
Absorbing this factor and the numerical constants into a universal constant $C$ yields the claimed bound.


\end{proof}



\end{document}